\documentclass[10pt,twocolumn,letterpaper]{article}

\usepackage[pagenumbers]{cvpr}

\usepackage{makecell}
\usepackage{tabularx}

\definecolor{cvprblue}{rgb}{0.21,0.49,0.74}
\usepackage[pagebackref,breaklinks,colorlinks,allcolors=cvprblue]{hyperref}

\title{Evaluating Physics Evolution Ability of World Models: Benchmark, Criteria, and Rectification}

\author{%
Liming Wan\textsuperscript{1}
\quad
Lisheng Wen\textsuperscript{1}
\quad
Lei Zhang\textsuperscript{1,\ensuremath{\dagger}}
\\[0.3em]
\textsuperscript{1}Chongqing University
}

\AddToHookNext{cmd/@maketitle/after}{\vspace{-8pt}
\noindent\begin{minipage}{\textwidth}
  \centering
  \captionsetup{type=figure,skip=3pt}
  \includegraphics[width=0.95\linewidth]{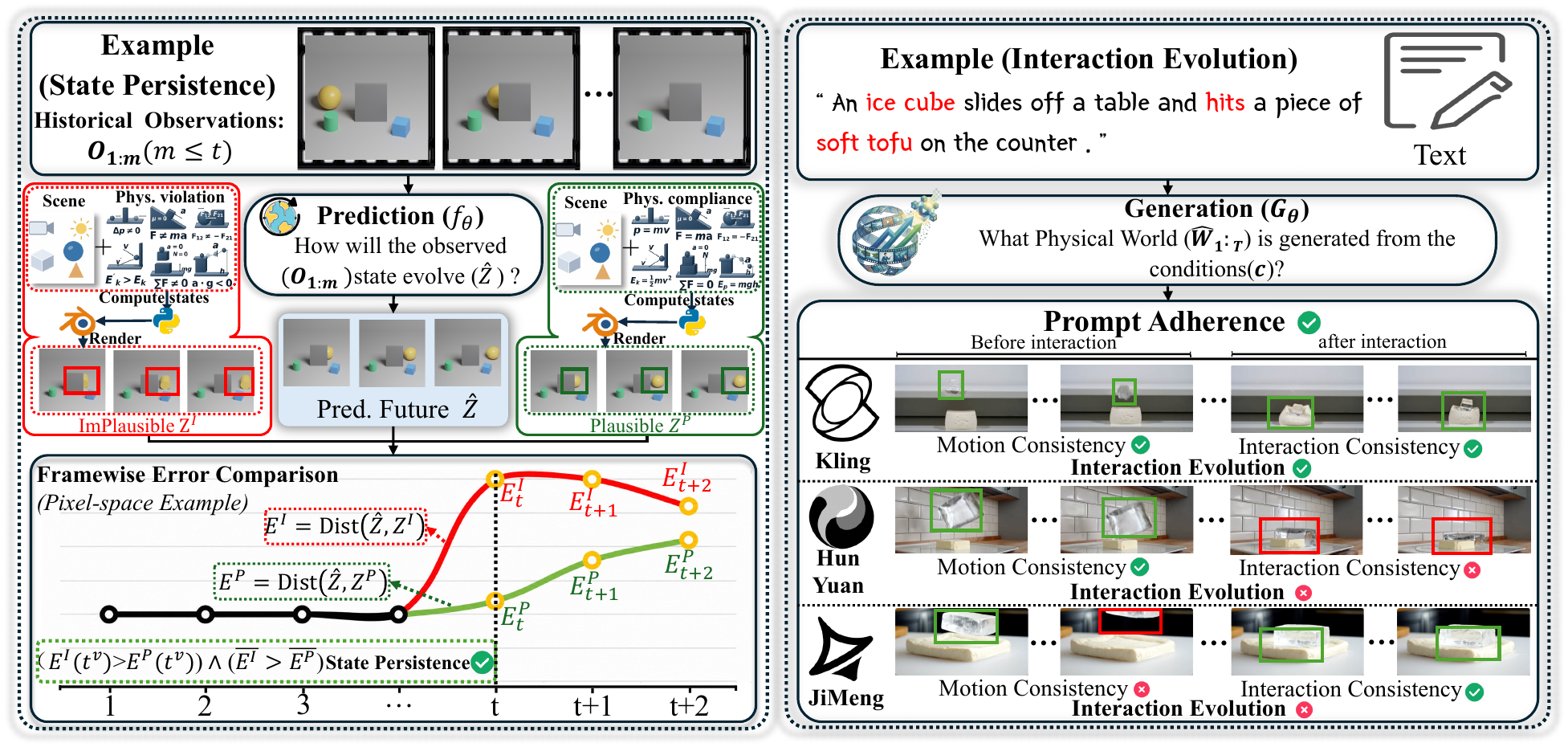}
  \par
  {\small
    \makebox[0.5\linewidth][c]{\hypertarget{fig:pe_a}{(a) Predictive world models}}\hfill
    \makebox[0.5\linewidth][c]{\hypertarget{fig:pe_b}{(b) Generative world models}}\par
  }
  \caption{\textbf{An exhibition of PhyEvo-Bench.} \textbf{(a) Evaluating a predictive world model under State Persistence criterion.} Conditioned on historical observations, the model evolves physics states by forecasting a future $\hat{Z}$. We then render a plausible future $Z^{P}$ and an implausible future $Z^{I}$ that violates a physical rule from the violation onset ($t^v$). The prediction $\hat{Z}$ is evaluated as physically correct only if it is closer to $Z^{P}$ than to $Z^{I}$, both on average and at the onset. \textbf{(b) Evaluating a generative world model under Interaction Evolution criterion.} Given prompts with unspecified outcomes, the model evolves physics states by generating a video. Annotators assess prompt adherence and the object states before and after interaction. A video is evaluated as physically correct only if it passes all judgments. }
  \label{fig:physical_evaluation}
\end{minipage}\par\bigskip
}

\begin{document}

\maketitle

\begingroup
\renewcommand{\thefootnote}{\ensuremath{\dagger}}
\footnotetext[1]{Corresponding author.}
\endgroup

\begin{abstract}
Recent advances in world models have significantly improved their ability to model physical state evolution. Predictive models forecast future physical states from historical observations, and generative models depict evolving states through video generation conditioned on prompts. However, these models often produce physically implausible results with incoherent object states and unrealistic interaction responses, and existing benchmarks are unable to effectively identify these two failure modes. To mitigate this limitation, as shown in Fig.~\ref{fig:physical_evaluation}, we introduce \textbf{PhyEvo-Bench}, a Physical State Evolution Benchmark that evaluates whether object states evolve in a physically plausible way based on the proposed two key criteria: \textbf{State Persistence} (SP) and \textbf{Interaction Evolution} (IE). SP tests whether objects maintain coherent states across representative motion and occlusion scenarios, while IE tests whether object states respond plausibly to interaction conditions. Pilots on 18 predictive and generative models show that physically implausible states occur frequently, especially after occlusion and at the beginning of interaction. We therefore propose \textbf{History-Guided State Rectification} (HSR), a training-free method that leverages reliable early states to guide the rectification of later implausible states. Extensive experiments demonstrate that PhyEvo-Bench and HSR drive advances in modeling physically plausible state evolution, paving the way for more reliable and physically grounded world modeling.
\end{abstract}

\section{Introduction}
\label{sec:intro}

\begin{figure}[t]
  \captionsetup{skip=3pt,belowskip=-6pt}
  \centering
  \begin{subfigure}[t]{\linewidth}
    \phantomsubcaption\label{fig:occlusion_example}%
    \noindent\makebox[\linewidth][l]{\hspace{1pt}\fontsize{6.5}{7}\selectfont\bfseries\subref*{fig:occlusion_example}}\par
    \vspace{1pt}\nointerlineskip
    \noindent\includegraphics[
      trim=61bp 107bp 79bp 135bp,clip,width=\linewidth]{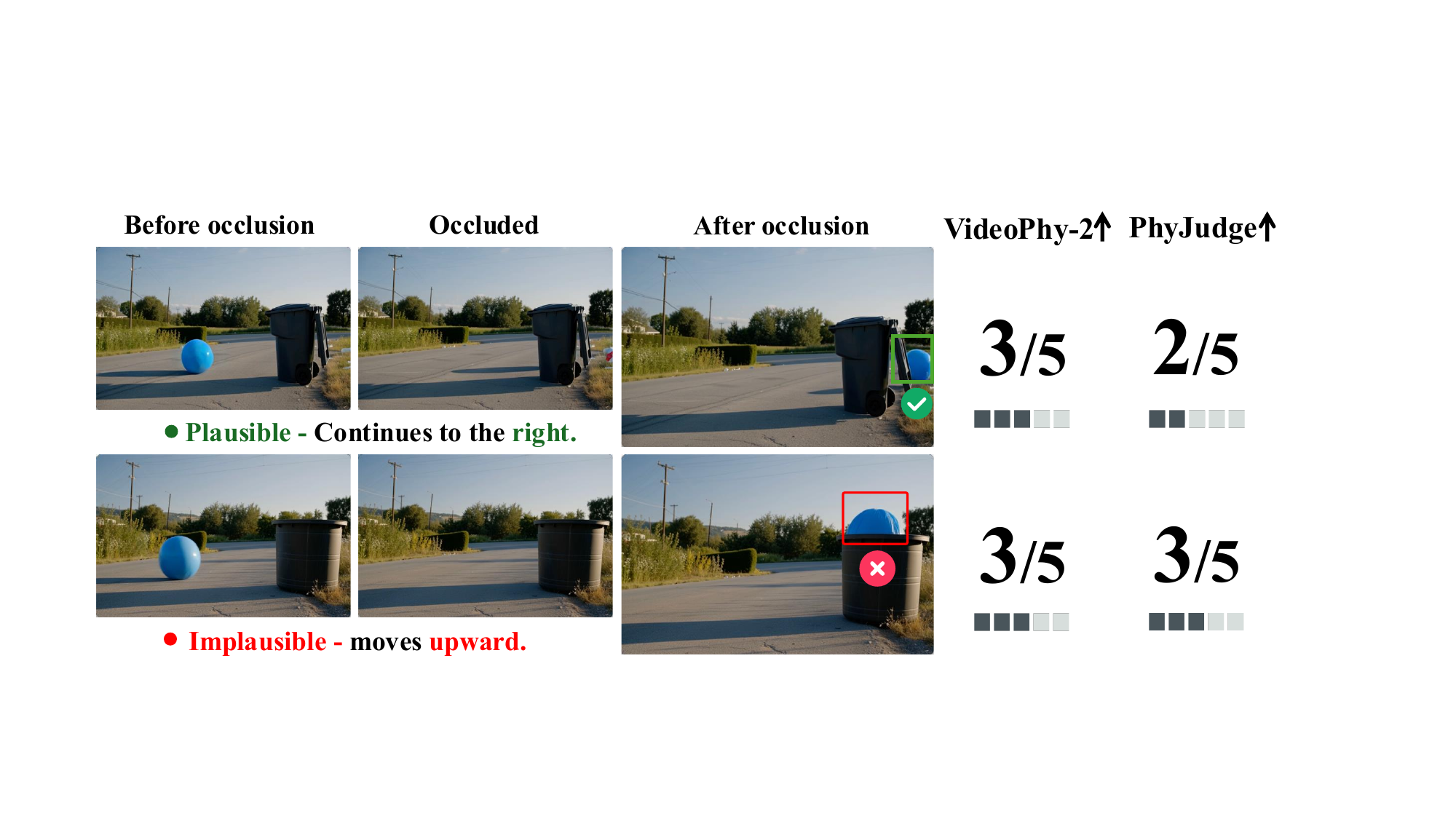}
  \end{subfigure}\par\vspace{4pt}
  \begin{subfigure}[t]{0.52459\linewidth}
    \vspace{0pt}
    \centering
    \phantomsubcaption
    \label{fig:predict_det}
    \includegraphics[width=\linewidth]{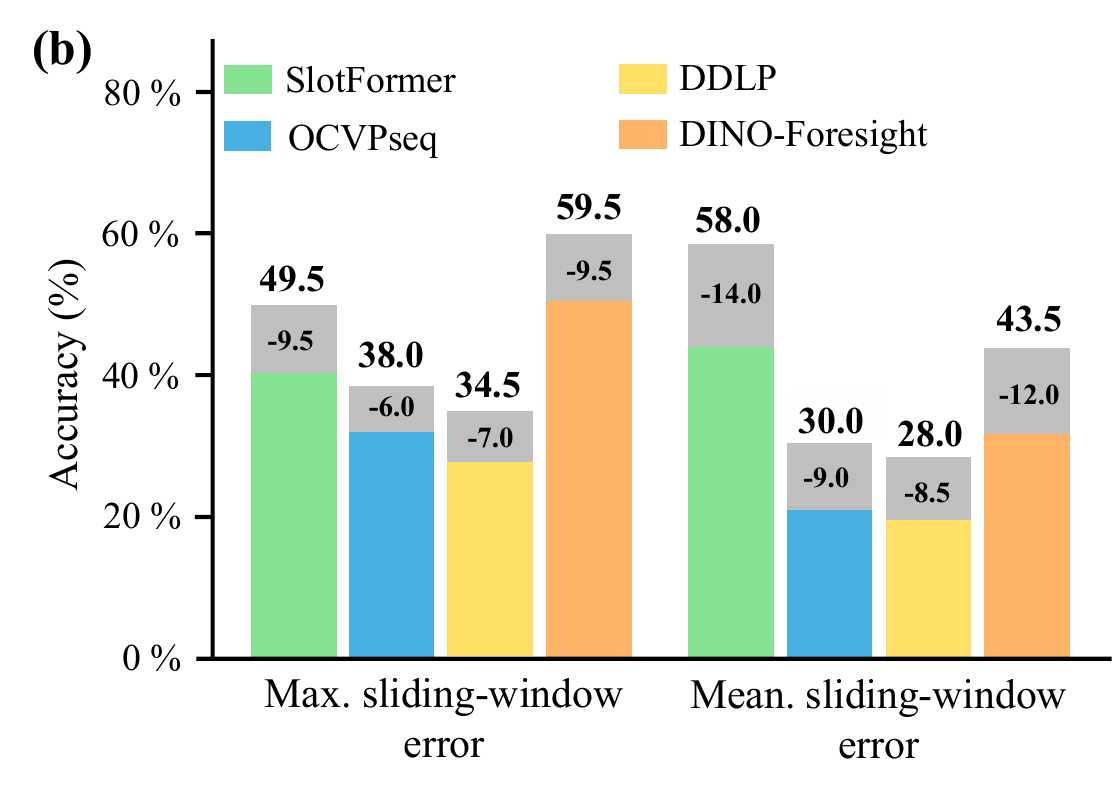}%
  \end{subfigure}\hfill
  \begin{subfigure}[t]{0.45082\linewidth}
    \vspace{0pt}
    \centering
    \phantomsubcaption
    \label{fig:gen_gap}
    \includegraphics[width=\linewidth]{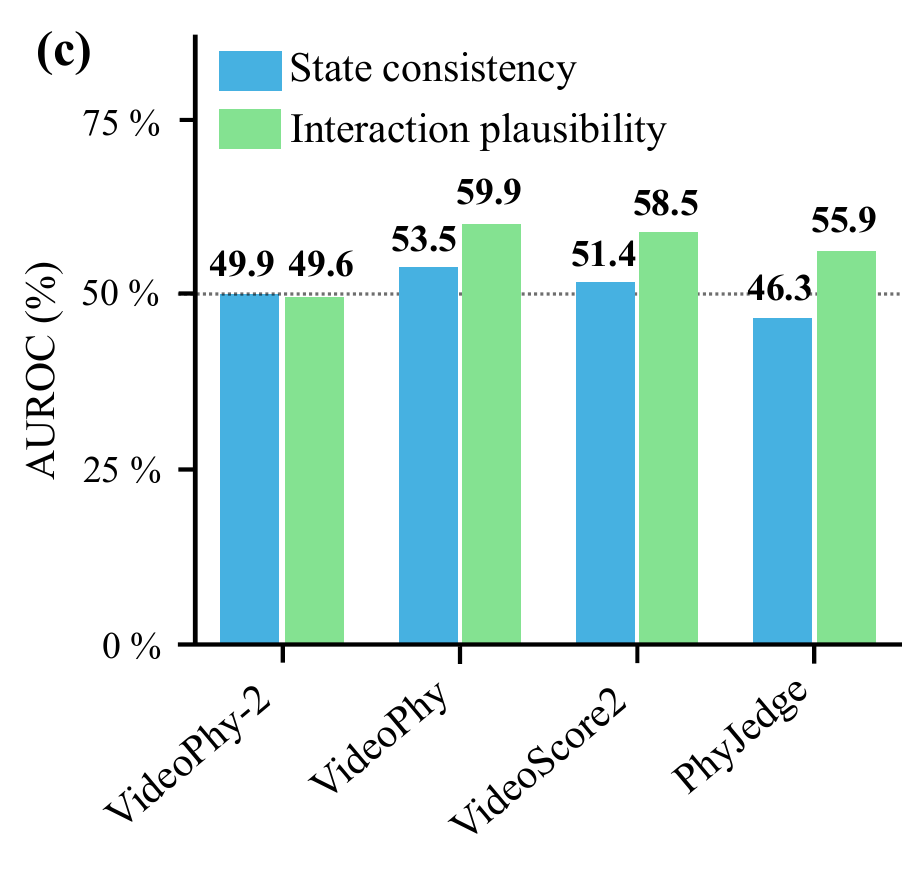}%
    
  \end{subfigure}
  \caption{\textbf{Physical plausibility diagnostics.} \textbf{(a)} Scores for plausible and implausible videos.
\textbf{(b)} Predictive evaluation with max/mean sliding-window errors, gray segments mark cases that are correct overall but wrong at violation onset.
\textbf{(c)} AUROC of automated evaluators against human judgments.}
  \label{fig:diagnostics}
\end{figure}

World models have become a prominent paradigm for modeling physical state evolution, supporting diverse applications such as planning~\cite{assran2025vjepa2,zhou2025dinowm}, interactive simulation~\cite{bruce2024genie}, and embodied AI~\cite{yang2024unisim}.  These applications typically rely on predictive or generative world models~\cite{ha2018worldmodels,assran2025vjepa2,wan2025}, both of which are required to produce physically plausible object states that remain coherent over time and evolve realistically under object interactions. As shown in Fig.~\ref{fig:occlusion_example}, the ball remaining coherent before and after occlusion by the trash bin is satisfactory, and its sudden upward motion after occlusion is physically implausible and should be rejected. 

However, automated evaluators used in existing benchmarks, such as the VideoPhy-2~\cite{bansal2025videophy2} and PhyJudge~\cite{lin2026phyground}, assign similar or even higher physical scores to the implausible video, failing to distinguish the acceptable state from the implausible one and thus resulting in unreliable assessments. 
We conduct systematic evaluations to verify this failure is common in existing benchmarks. 
For predictive world models, we use two representative metrics, maximum and mean sliding-window prediction errors~\cite{garrido2025intuitive,bordes2025intphys2}, to assess whether the predicted states by four representative models~\cite{wu2023slotformer,villar2023ocvp,daniel2024ddlp,karypidis2025dinofore} on 200 rendered video pairs are closer to the plausible future, i.e., whether the physical state evolution is plausible. As shown in Fig.~\ref{fig:predict_det}, for SlotFormer under the maximum-error metric, 49.5\% of the pairs are judged correct, whereas 9.5\% of them are actually closer to implausible future states at the violation onset. This pattern also holds under the mean-error metric for other three models, indicating that these benchmarks cannot effectively identify whether a predictive world model produces plausible object-state evolution. 
For generative world models, as shown in Fig.~\ref{fig:gen_gap}, four automated physical evaluators~\cite{bansal2024videophy,bansal2025videophy2,he2025videoscore2,lin2026phyground} yield near-chance AUROC against human judgments on 200 videos from models, suggesting that they are not reliable indicators for object-state correctness and highlighting a limitation of current benchmarks.

To address these limitations, we first identify two key \textbf{criteria} for plausible object-state evolution: (a) \textbf{State Persistence} (SP), which requires objects to maintain consistency in identity, appearance, and trajectory during motion across occlusion; and (b) \textbf{Interaction Evolution} (IE), which requires object states to respond plausibly under interaction conditions. 
Building on these two criteria, we propose \textbf{PhyEvo-Bench}, a Physical State Evolution Benchmark that requires models to produce SP- and IE-related outputs and supports effective physical-plausibility evaluation for these outputs. 
For example, as shown in Fig.~\ref{fig:physical_evaluation}\hyperlink{fig:pe_a}{a}, we construct a historical observation serving as conditioning data to (i) elicit a predictive world model to forecast future object states in SP-related motion and occlusion scenarios, and (ii) render a plausible future that follow physical rules and an implausible future that violates a physical rule at a predefined violation onset. 
We consider a predicted state plausible if it is closer to a plausible future than to an implausible future, and accordingly design Pairwise Accuracy (PairAcc) and Violation-Sensitive Accuracy (VSA) metrics to evaluate the predicted state over entire sequences and at the violation onset. 
Fig.~\ref{fig:physical_evaluation}\hyperlink{fig:pe_b}{b} shows an IE example for a generative model, where we use outcome-unspecified prompts to elicit IE-related outputs and design pass/fail metrics to evaluate interaction realism. 
These criterion-based judgments, combined with the annotated violation onset and outcome-unspecified prompts, enable PhyEvo-Bench to provide systematic and interpretable evaluation.

Furthermore, we conduct pilot experiments on the proposed PhyEvo-Bench with 18 predictive and generative world models, demonstrating that existing representative models often produce physically implausible state evolution, especially after occlusion and at the beginning of interactions. 
Specifically, an object’s early states are reliable and remain within the normal range of its state changes, whereas its later states often deviate from this range and become physically implausible. 
Thus, to correct such implausible states, we propose \textbf{History-Guided State Rectification} (HSR), a training-free strategy that estimates normal range from each object’s history and rectifies only those later states that fall outside it, so that each object evolves consistently with its own history. 

Our main contributions are summarized as follows:

\begin{itemize}
	\item \textbf{Plausibility Criteria:} We identify two key criteria, State Persistence and Interaction Evolution, for a world model to evolve object states plausibly. 
	
    \item \textbf{Physical State Evolution Benchmark:} Based on these criteria, we introduce PhyEvo-Bench, which requires models to generate criterion-related outputs and enables effective evaluation of their physical plausibility. 

    \item \textbf{History-Guided State Rectification:} Motivated by the phenomena observed on PhyEvo-Bench, we propose HSR, a training-free method that rectifies later object states using each object's reliable early states, improving both SP and IE for world models. 

\end{itemize}

\section{Related Work}
\label{sec:related_work}


\noindent\textbf{Physical evaluation of predictive world models.} Predictive evaluations assess physical understanding through event prediction or video plausibility judgments. Physion~\cite{bear2021physion} evaluates whether models can predict future contact between two objects from preceding frames. Violation-of-expectation (VoE) benchmarks, including IntPhys~\cite{intphys} and ADEPT~\cite{adept}, test whether a model finds an impossible video more surprising than a matched possible one. IntPhys 2 measures prediction errors in sliding windows~\cite{bordes2025intphys2}, and common protocols use the maximum or mean window error to judge prediction plausibility~\cite{garrido2025intuitive}. VoE benchmarks thus provide controlled contrasts between plausible and implausible events. From a world-model perspective, however, two gaps remain. (1) These datasets are organized around physical principles rather than object state evolution. Each video is labeled by the principle it violates, but not by which object state deviates or when, leaving failures untraceable. (2) A correct judgment based on aggregate errors does not show whether the prediction is closer to the plausible future when the violation first appears. PhyEvo-Bench instead designs its video pairs around object state evolution and evaluates predictions at the annotated violation onset.

\noindent\textbf{Physical evaluation of generative world models.} Generative models are typically evaluated by having vision-language models or human raters score each video for physical commonsense or adherence to physical laws~\cite{bansal2024videophy,bansal2025videophy2,t2vphysbench,phyworldbench,phygenbench}. Recent benchmarks extend evaluation to uncommon interactions~\cite{tailor}, conservation laws~\cite{morpheus}, and state consistency under interrupted observation~\cite{wrbench,stevobench}. These benchmarks cover a wide range of physical phenomena and provide scalable assessments of overall physical plausibility. From a world-model perspective, however, two gaps remain. (1) Many prompts specify the expected outcome, so a correct video may reflect prompt following rather than the model's own inference of how object states evolve. (2) An overall score cannot tell whether a failure lies in maintaining object states or in their response to interaction. PhyEvo-Bench instead leaves the outcome unspecified and judges these two aspects separately.

\noindent\textbf{Improving physical consistency.} Predictive models gain physical consistency through training with explicit object states~\cite{wu2023slotformer,song2024ock,singh2021swb} or through training-free corrections based on conserved quantities~\cite{invariant2026} or new observations~\cite{fbfm2026}. For video generation, training-free methods refine the initial noise or steer sampling with external feedback~\cite{wu2024freeinit,xue2025phyt2v}. These methods show that physical consistency can be improved at inference time. We follow this direction and rectify each object's later states using its reliable early states.
\section{Benchmark and Evaluation Criteria}
\label{sec:benchmark}
\subsection{The Proposed PhyEvo-Bench}
\label{sec:benchmark-construction}
\label{sec:sp-ie}

To evaluate the physical modeling capability of world models, we first construct PhyEvo-Bench. 

\noindent\textbf{PhyEvo-Bench for predictive world models.} Predictive world models model physical states by predicting the future; therefore, whether the predicted future is close to a plausible future reflects their physical modeling capability. To evaluate the models, we use Blender to render video pairs with the same scene, initial object states, and camera viewpoint, where each pair $n$ consists of a plausible video and an implausible video. The plausible video follows physical rules, while the implausible video modifies the state of the target object from the annotated violation onset $t_n^v$ onward, introducing a specific physical-rule violation designed for either SP or IE. A model's physical modeling capability is convincing only if its predicted future is closer to the plausible future both across the entire sequence and at the moment of physical-rule violation. For SP, the target object disappears without cause or changes identity during motion, or reappears after occlusion with an inconsistent appearance, as shown in Fig.~\ref{fig:physical_evaluation}\hyperlink{fig:pe_a}{a}. For IE, the objects respond implausibly to the interaction. Frames before $t_n^v$ serve as historical observations, while the remaining frames in the plausible and implausible videos form the plausible future $Z_n^P$ and the implausible future $Z_n^I$, respectively.

\noindent\textbf{PhyEvo-Bench for generative world models.} Generative world models model physical states through conditional video generation; therefore, whether the object states in the generated video are plausible to human perception reflects their physical modeling capability. To evaluate the models, we design prompts that specify only the initial conditions of an event, requiring the model to generate a physically plausible evolution process. SP prompts describe only the object's initial state and how it becomes occluded, and do not specify its state after reappearance. While the object is occluded, the generated frames do not show it either. The model must carry the object's state forward from before it was hidden, and whether the state remains consistent when the object reappears directly reflects its ability to maintain it. IE prompts describe the types, materials, initial positions, and motion of objects about to come into contact, leaving the model to infer how they respond, as shown in Fig.~\ref{fig:physical_evaluation}\hyperlink{fig:pe_b}{b}. We construct 300 SP prompts by varying the objects, occluders, and covers, and 300 IE prompts by varying the combinations of object types and materials. 

\begin{figure}[t]
\centering
\captionsetup{skip=3pt}
\includegraphics[width=\columnwidth]{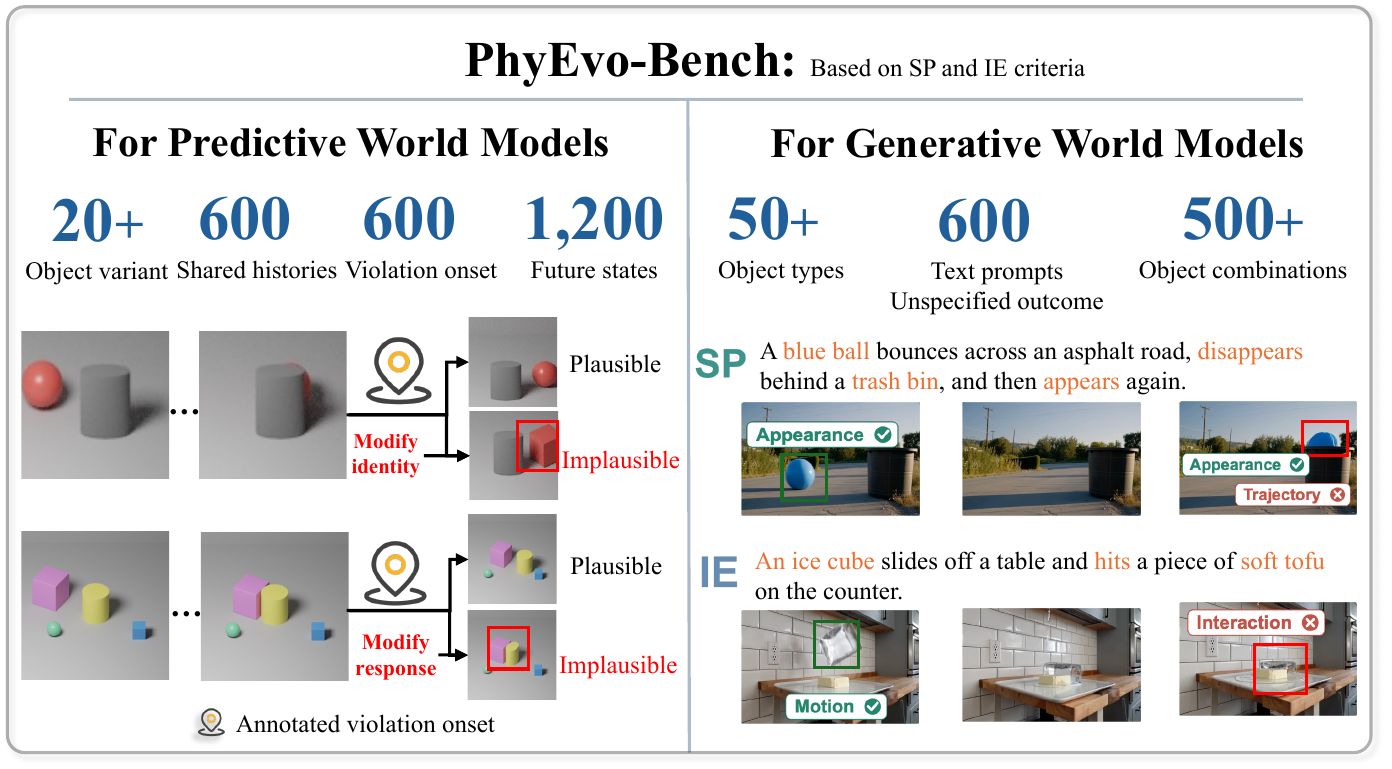}
\caption{\textbf{Overview of PhyEvo-Bench}, with statistics and examples for predictive and generative world models. The generative examples illustrate physical inconsistencies in videos generated by the evaluated models from the corresponding prompts.}
\label{fig:benchmark_stats}
\end{figure}

\noindent\textbf{Quality control.} For each predictive pair, two independent reviewers confirm that the two videos are identical before the annotated onset. They also confirm that the implausible video contains only the violation we introduced, without additional errors. Each generative prompt is checked by two independent reviewers for scene plausibility and for hints about the outcome. GPT-5.4 and DeepSeek-V4 additionally flag semantic conflicts for revision. Fig.~\ref{fig:benchmark_stats} gives an overview of PhyEvo-Bench.
More construction details and examples are given in the \textbf{supplementary material}.

\subsection{The Proposed Criteria for Physical Evaluation}
\label{sec:evaluation-criteria}

Based on model-inferred physical states in PhyEvo-Bench, we design evaluation metrics for predictive and generative world models, respectively, centered on SP and IE criteria. 

\noindent\textbf{Criteria for predictive world models.} We judge whether a model's prediction is closer to the plausible future, both overall and at the violation onset. The model takes only the historical observations as input and predicts the future $\widehat{Z}$ in its output space of pixels, latent features, or object slots. For each pair, we encode both futures into this space with the model's encoder, unless it predicts pixels, and at each predicted step $t$ measure the errors $E^{P}(t)$ and $E^{I}(t)$ between the prediction and the plausible (P) and implausible (I) futures, using the distance that the model itself uses to compare predictions with targets. Following existing violation-of-expectation evaluation~\cite{intphys,garrido2025intuitive,bordes2025intphys2}, \textbf{Pairwise Accuracy (PairAcc)} compares the mean errors $\overline{E}^{P}$ and $\overline{E}^{I}$ over all predicted steps,
\begin{equation}
\mathrm{PairAcc}_n=\mathbb{I}\left[\overline{E}^{I}_n>\overline{E}^{P}_n\right] ,
\label{eq:pairacc}
\end{equation}
where $\mathbb{I}[\cdot]$ equals 1 if the condition holds and 0 otherwise. PairAcc measures whether the prediction is, on average, closer to the plausible future. From a world-model perspective, however, the mean error cannot reveal whether the prediction is already closer to the plausible future at the violation onset. The state at this moment determines the subsequent evolution. A prediction that is already closer to the implausible future here therefore means that the model has not correctly modeled the physical rules behind this evolution. The model's prediction can be closer to the plausible future on average, yet closer to the implausible future at the violation onset (Fig.~\ref{fig:predict_det}). We therefore propose \textbf{Violation-Sensitive Accuracy (VSA)}, which assesses whether the prediction remains closer to the plausible future at the annotated violation onset $t_n^v$,
\begin{equation}
\mathrm{VSA}_n=\mathbb{I}\left[E^{I}_n(t_n^v)>E^{P}_n(t_n^v)\right].
\label{eq:vsa}
\end{equation}
A model's prediction satisfies the SP or IE criterion only if it passes both metrics. For each model, the SP and IE scores are the percentages of the $N$ pairs on which its prediction satisfies the corresponding criterion:
\begin{equation}
\begin{gathered}
\mathrm{SP}=\frac{1}{N}\sum_{n\in\mathcal{P}_{\mathrm{SP}}}\left[\mathrm{PairAcc}_n\land\mathrm{VSA}_n\right],\\[4pt]
\mathrm{IE}=\frac{1}{N}\sum_{n\in\mathcal{P}_{\mathrm{IE}}}\left[\mathrm{PairAcc}_n\land\mathrm{VSA}_n\right],
\end{gathered}
\label{eq:pred-score}
\end{equation}
where $\mathcal{P}_{\mathrm{SP}}$ and $\mathcal{P}_{\mathrm{IE}}$ are the sets of $N$ SP and IE pairs, and $\land$ denotes logical AND, which equals 1 only when both metrics equal 1.

We further report two auxiliary metrics: AUC, which measures how well prediction errors separate plausible from implausible futures across all pairs, and Localization MAE (Loc.\ MAE), which measures the average absolute difference between detected and annotated violation onset frames. Both are defined in the \textbf{supplementary material}.

\noindent\textbf{Criteria for generative world models.} We judge whether the object states in each generated video are consistent with the video's earlier states and interaction conditions. Automated evaluators are not reliable for this judgment, as their scores are near chance compared with human judgments of object states (Fig.~\ref{fig:gen_gap}), so we rely on human annotators. Each judgment is made by three trained annotators, and the final judgment is decided by majority vote. Inter-annotator agreement (Fleiss' $\kappa$) is reported in the supplementary material. The annotators give pass/fail judgments rather than graded scores. This is because a world model simulates how the world evolves, and physical rules act as constraints on its states rather than as measures of quality. A state either satisfies a rule or violates it. Even if the video looks natural, a violated rule makes the simulated world wrong. Accordingly, for each criterion, annotators make such judgments on three binary metrics, where \textit{one checks whether the video follows the prompt} and \textit{another two check the object states at different stages}. Specifically, \textbf{Prompt Adherence (PA)} assesses whether the specified objects are present and the specified events occur as described in the prompt. For SP, \textbf{Appearance Consistency (AC)} and \textbf{Trajectory Consistency (TC)} assess whether the object's appearance stays consistent and whether its position and trajectory stay continuous over time, including across occlusion or covering. For IE, \textbf{Motion Consistency (MC)} assesses whether the motion before interaction is consistent, and \textbf{Interaction Consistency (IC)} assesses whether the response during and after interaction agrees with the preceding motion and the objects' materials. A generated video satisfies the SP or IE criterion only if it passes all three metrics. For each model, the SP and IE scores are the percentages of its $N$ generated videos that satisfy the corresponding criterion:
\begin{equation}
\begin{gathered}
\mathrm{SP}=\frac{1}{N}\sum_{i\in\mathcal{V}_{\mathrm{SP}}}\left[\mathrm{PA}_i\land\mathrm{AC}_i\land\mathrm{TC}_i\right],\\[4pt]
\mathrm{IE}=\frac{1}{N}\sum_{i\in\mathcal{V}_{\mathrm{IE}}}\left[\mathrm{PA}_i\land\mathrm{MC}_i\land\mathrm{IC}_i\right],
\end{gathered}
\label{eq:gen-score}
\end{equation}
where $\mathcal{V}_{\mathrm{SP}}$ and $\mathcal{V}_{\mathrm{IE}}$ are the sets of $N$ videos generated from the SP and IE prompts.

\subsection{Comparison with Existing Benchmarks}
\label{sec:comparison}
Table~\ref{tab:cmp} compares PhyEvo-Bench with existing physical evaluation benchmarks. Existing predictive benchmarks organize their video pairs by the physical principle that is violated and judge a model by its aggregate error over each video. In PhyEvo-Bench, the two videos in a pair differ only in the state of one object after a controlled onset, so we can evaluate whether the predicted object state evolves plausibly. Existing generative benchmarks cover either interaction or state persistence. PhyEvo-Bench covers both and judges the object states before and after occlusion or interaction. In this way, PhyEvo-Bench probes the underlying capability of world models to evolve object states.

\begin{table}[t]
\centering
\captionsetup{skip=2pt}
\caption{\textbf{Comparison with existing physical evaluation benchmarks.} Pers.\ and Inter.\ indicate whether a benchmark evaluates object persistence over time and responses to interaction. Onset is the frame where the physical violation begins.}
\label{tab:cmp}
\fontsize{7}{8.4}\selectfont
\definecolor{CmpYes}{HTML}{286A68}
\definecolor{CmpNo}{HTML}{91979E}
\definecolor{CmpTint}{HTML}{EBF3F2}
\newcommand{\cmpyes}{\textcolor{CmpYes}{\scriptsize$\checkmark$}}
\newcommand{\cmpno}{\textcolor{CmpNo}{\scriptsize$\times$}}
\newcommand{\cmpcell}[3]{\makebox[#1\columnwidth][#2]{\strut#3}}
\newcommand{\cmpshade}[3]{\colorbox{CmpTint}{\cmpcell{#1}{#2}{#3}}}
\setlength{\fboxsep}{0pt}
\setlength{\tabcolsep}{0pt}
\renewcommand{\arraystretch}{1.1}
\setlength{\heavyrulewidth}{0.5pt}
\setlength{\lightrulewidth}{0.3pt}
\setlength{\aboverulesep}{0.8pt}
\setlength{\belowrulesep}{1pt}
\scalebox{1.00}{%
\begin{minipage}{\columnwidth}
\centering
\begin{tabular}{@{}lccccc@{}}
\toprule
\cmpcell{0.34}{l}{\hspace{3pt}\textbf{(a) Predictive}}
& \cmpcell{0.075}{c}{\scriptsize Pers.}
& \cmpcell{0.075}{c}{\scriptsize Inter.}
& \cmpcell{0.15}{c}{\scriptsize
  \begin{tabular}[c]{@{}c@{}}Paired\\[-1pt]futures\end{tabular}}
& \cmpcell{0.18}{c}{\scriptsize
  \begin{tabular}[c]{@{}c@{}}Annotated\\[-1pt]onset\end{tabular}}
& \cmpcell{0.18}{c}{\scriptsize
  \begin{tabular}[c]{@{}c@{}}Onset\\[-1pt]evaluation\end{tabular}} \\
\midrule
\hspace{3pt}Physion~\cite{bear2021physion}
& \cmpno & \cmpyes & \cmpno & \cmpno & \cmpno \\
\hspace{3pt}IntPhys~\cite{intphys}
& \cmpyes & \cmpno & \cmpyes & \cmpno & \cmpno \\
\hspace{3pt}ADEPT~\cite{adept}
& \cmpyes & \cmpyes & \cmpyes & \cmpno & \cmpno \\
\hspace{3pt}IntPhys 2~\cite{bordes2025intphys2}
& \cmpyes & \cmpyes & \cmpyes & \cmpno & \cmpno \\
\addlinespace[0.3pt]
\cmpshade{0.34}{l}{\hspace{3pt}\textbf{PhyEvo-Bench}}
& \cmpshade{0.075}{c}{\cmpyes}
& \cmpshade{0.075}{c}{\cmpyes}
& \cmpshade{0.15}{c}{\cmpyes}
& \cmpshade{0.18}{c}{\cmpyes}
& \cmpshade{0.18}{c}{\cmpyes} \\
\bottomrule
\end{tabular}\par\vspace{1.5pt}

\begin{tabular}{@{}lcccc@{}}
\toprule
\cmpcell{0.34}{l}{\hspace{3pt}\textbf{(b) Generative}}
& \cmpcell{0.075}{c}{\scriptsize Pers.}
& \cmpcell{0.075}{c}{\scriptsize Inter.}
& \cmpcell{0.255}{c}{\scriptsize
  \begin{tabular}[c]{@{}c@{}}Unspecified\\[-1pt]outcome\end{tabular}}
& \cmpcell{0.255}{c}{\scriptsize
  \begin{tabular}[c]{@{}c@{}}Stage-wise\\[-1pt]judgment\end{tabular}} \\
\midrule
\hspace{3pt}PhysVidBench~\cite{sanli2026physvidbench}
& \cmpno & \cmpyes & \cmpno & \cmpno \\
\hspace{3pt}TAILOR~\cite{tailor}
& \cmpno & \cmpyes & \cmpyes & \cmpno \\
\hspace{3pt}Morpheus~\cite{morpheus}
& \cmpno & \cmpyes & \cmpyes & \cmpno \\
\hspace{3pt}StEvo-Bench~\cite{stevobench}
& \cmpyes & \cmpno & \cmpyes & \cmpno \\
\hspace{3pt}MemoBench~\cite{memobench}
& \cmpyes & \cmpno & \cmpyes & \cmpyes \\
\addlinespace[0.3pt]
\cmpshade{0.34}{l}{\hspace{3pt}\textbf{PhyEvo-Bench}}
& \cmpshade{0.075}{c}{\cmpyes}
& \cmpshade{0.075}{c}{\cmpyes}
& \cmpshade{0.255}{c}{\cmpyes}
& \cmpshade{0.255}{c}{\cmpyes} \\
\bottomrule
\end{tabular}
\end{minipage}%
}
\end{table}

\section{History-Guided State Rectification}
\label{sec:rectification}

World models must keep each object's state consistent with its earlier states as it evolves, yet their later predictions and generations often contain inconsistent object states. We propose History-Guided State Rectification (HSR) to address this problem. Our idea is to constrain later states to the normal range of the early states. Early states are reliable, as they come directly from the input, namely the historical frames or the initial conditions in the prompt, so their variation gives the normal range of the object's state. Later states, however, are inferred by the model without new observations, and their errors are never corrected against the early states, so these errors accumulate and push the states outside this range.

\subsection{Rectifying Predicted States}
\label{sec:hsr-predictive}
Both SP and IE assess whether a model produces physically consistent object states over future intervals, without new input. In autoregressive prediction, however, predicted states are fed back as inputs, so errors accumulate along the rollout~\cite{bengio2015scheduled}. Motivated by this, we draw on the projection principle of constrained Kalman filtering~\cite{simon2010kalman} and use projection onto a constraint set estimated from historical observations to guide the correction. We first derive the basic projection using the unscaled historical radius and full correction. Let $u_1,\ldots,u_m$ denote the historical values of the selected state or features, with mean $c$ and largest deviation $R$,
\begin{equation}
c=\frac{1}{m}\sum_{i=1}^{m}u_i,\qquad R=\max_{1\leq i\leq m}\|u_i-c\|_2.
\label{eq:hsr-pred-range}
\end{equation}
We define the ball centered at $c$ with radius $R$. It contains all historical values and thus defines the range of this state's variation. For the current prediction $y$, let $d=\|y-c\|_2$. A prediction inside the ball ($d\leq R$) is left unchanged, whereas one outside it exceeds the historical range and is rectified.
Rather than replacing $y$ with the mean $c$, we move it onto the boundary so that as much of the model's prediction as possible is preserved. We therefore obtain the rectified prediction $a$ by projecting $y$ onto the ball:
\begin{equation}
\min_a \|y-a\|_2 \quad \text{s.t.}\quad \|a-c\|_2\leq R.
\label{eq:hsr-pred-proj}
\end{equation}
For $y$ outside the ball, the closest point lies on the segment from $y$ to $c$. Any point on this segment can be written as
\begin{equation}
a=(1-\beta)\,y+\beta\,c,
\label{eq:hsr-pred}
\end{equation}
where $\beta\in[0,1]$ is the fraction along the segment from $y$ to $c$, so that $\beta=0$ gives $a=y$ and $\beta=1$ gives $a=c$. Since $a-c=(1-\beta)(y-c)$, the distance from $a$ to $c$ is $(1-\beta)d$. Requiring $a$ to lie on the boundary of the ball, i.e., $\|a-c\|_2=R$, gives $(1-\beta)d=R$, hence $\beta=1-R/d$. Combining the inside and outside cases, we set
\begin{equation}
\beta=\max\!\left(0,\,1-R/d\right),
\label{eq:hsr-pred-beta}
\end{equation}
with $\beta=0$ when $d=0$. When applied within an autoregressive feedback loop, rectified states are used in subsequent prediction steps. The proof that $a$ is the closest point for the basic projection, together with the selected representations, correction locations, parameter settings, and implementation variants, is given in the \textbf{supplementary material}.

\subsection{Rectifying Generated States}
\label{sec:hsr-generative}

An occluded object changes only in visibility, so it should reappear consistent with its pre-occlusion state. Since no visible frames constrain the object during occlusion, however, it often reappears in a different states. Before interaction, the object's motion should follow its initial conditions, yet generated videos can show the object reacting before interaction begins~\cite{guan2026physrepair}, so the interaction starts from erroneous conditions and yields an incorrect outcome. To address these failures, HSR uses the object's state in correctly generated early frames as a reference to rectify its later state during sampling.

For occlusion, the reference frame is the last frame before occlusion in which the object is fully visible, as it holds the object's recent complete state. For interaction, it is the first frame in which the object is fully visible and not yet in contact, as later frames may show a response before contact. The reference $r$ is the object's latent in this frame, saved at every denoising step of the initial generation. From this frame, the trajectory predictor MYRIAD~\cite{myriad} predicts where the object should appear in subsequent frames. The first frame at which this prediction does not match the object position segmented by SAM3~\cite{sam3} in the initial video marks the error onset, and we mark this and subsequent frames as frames to be rectified.

We then regenerate the video with the same configuration. At each denoising step, for each frame to be rectified, let $x$ be the latent inside the region predicted by MYRIAD. Directly replacing $x$ with the $r$ saved at the same step copies the object's state from the reference frame, but it also discards the scene in $x$. We therefore blend the two with a weight $\beta\in[0,1]$,
\begin{equation}
x_{\mathrm{in}}=(1-\beta)\,x+\beta\,r,
\label{eq:hsr-blend}
\end{equation}
and feed $x_{\mathrm{in}}$ to the frozen model in place of $x$, repeating this at each denoising step with an updated $\beta$. 

As for predicted states, $\beta$ follows from the normal range of the early states. Let $\rho$ be the largest squared Mahalanobis distance from $r$ to the object's latents in the frames before the error onset, which bounds how much the object normally changes, and let $D$ be the squared Mahalanobis distance from $r$ to $x$. Since $x_{\mathrm{in}}-r=(1-\beta)(x-r)$, the blended distance is $(1-\beta)^2D$, and the smallest $\beta$ that keeps it within $\rho$ is
\begin{equation}
\beta=\max\left(0,\,1-\sqrt{\rho/D}\right).
\label{eq:hsr-beta}
\end{equation}
Thus, $\beta=0$ when $D\leq\rho$, keeping the current latent; only when $D>\rho$ does HSR rectify the object, and just enough to bring it back within $\rho$. The choice of rectified denoising steps, out-of-region handling, and covariance estimation are given in the \textbf{supplementary material}.
\begin{table*}[t]
  \centering
  \captionsetup{skip=3pt,width=0.94\textwidth}
  \caption{\textbf{Predictive results on PhyEvo-Bench}, with 300 pairs each for State Persistence (SP) and Interaction Evolution (IE). The SP and IE columns report the percentage of pairs for which both PairAcc and VSA are correct.}
  \label{tab:predictive_results}
  \setlength{\tabcolsep}{0pt}
  \setlength{\fboxsep}{0pt}
  \definecolor{PredGain}{HTML}{246857}
  \definecolor{PredLoss}{HTML}{994635}
  \definecolor{PredNeutral}{HTML}{62696E}
  \definecolor{PredTint}{HTML}{EBF3F2}
  \fontsize{8}{8.6}\selectfont
  \renewcommand{\arraystretch}{1.0}
  \setlength{\heavyrulewidth}{0.6pt}
  \setlength{\lightrulewidth}{0.3pt}
  \setlength{\aboverulesep}{1pt}
  \setlength{\belowrulesep}{1.2pt}
  \newcommand{\predcell}[3]{\makebox[#1\linewidth][#2]{\strut#3}}
  \newcommand{\predband}[1]{%
    \colorbox{PredTint}{\makebox[\linewidth][l]{\hspace{4pt}\strut\textbf{#1}}}}
  \newcommand{\predbase}[3]{%
    \makebox[#1][r]{#3}\hspace{1.5pt}\makebox[#2][l]{}}
  \newcommand{\predresult}[4]{%
    \makebox[#1][r]{#3}\hspace{1.5pt}\makebox[#2][l]{\scriptsize(#4)}}
  \begin{minipage}{0.94\textwidth}
  \centering
  \begin{tabular}{@{}lccccc@{}}
    \toprule
    \multicolumn{6}{@{}l@{}}{\predband{State Persistence (SP)}} \\
    \midrule
    \predcell{0.24}{l}{\hspace{4pt}Model}
    & \predcell{0.155}{c}{PairAcc$\uparrow$}
    & \predcell{0.155}{c}{VSA$\uparrow$}
    & \predcell{0.18}{c}{AUC$\uparrow$}
    & \predcell{0.11}{c}{Loc.\ MAE$\downarrow$}
    & \predcell{0.16}{c}{SP$\uparrow$} \\
    \midrule
    \hspace{4pt}\textbf{VideoMAE-V2}~\cite{wang2023videomaev2}
      & \predbase{22pt}{26pt}{46.33} & \predbase{22pt}{26pt}{52.67} & \predbase{30pt}{35pt}{41.53} & 0.489 & \predbase{22pt}{26pt}{36.33} \\
    \hspace{12pt}\textcolor{PredNeutral}{\textit{+ HSR}}
      & \predresult{22pt}{26pt}{\textbf{47.67}}{\textcolor{PredGain}{$\mathbf{+1.34}$}} & \predresult{22pt}{26pt}{\textbf{53.67}}{\textcolor{PredGain}{$\mathbf{+1.00}$}} & \predresult{30pt}{35pt}{\textbf{43.50}}{\textcolor{PredGain}{$\mathbf{+1.97}$}} & \textcolor{PredGain}{\textbf{0.476}} & \predresult{22pt}{26pt}{\textbf{37.67}}{\textcolor{PredGain}{$\mathbf{+1.34}$}} \\
    \addlinespace[2.5pt]
    \hspace{4pt}\textbf{OCVPSeq}~\cite{villar2023ocvp}
      & \predbase{22pt}{26pt}{59.33} & \predbase{22pt}{26pt}{67.67} & \predbase{30pt}{35pt}{64.80} & 0.101 & \predbase{22pt}{26pt}{57.00} \\
    \hspace{12pt}\textcolor{PredNeutral}{\textit{+ HSR}}
      & \predresult{22pt}{26pt}{\textbf{61.67}}{\textcolor{PredGain}{$\mathbf{+2.34}$}} & \predresult{22pt}{26pt}{67.67}{\textcolor{PredNeutral}{$0.00$}} & \predresult{30pt}{35pt}{\textbf{67.00}}{\textcolor{PredGain}{$\mathbf{+2.20}$}} & \textcolor{PredLoss}{0.114} & \predresult{22pt}{26pt}{\textbf{58.67}}{\textcolor{PredGain}{$\mathbf{+1.67}$}} \\
    \addlinespace[2.5pt]
    \hspace{4pt}\textbf{SAVi}~\cite{kipf2022savi}
      & \predbase{22pt}{26pt}{60.00} & \predbase{22pt}{26pt}{68.33} & \predbase{30pt}{35pt}{66.40} & 0.106 & \predbase{22pt}{26pt}{58.33} \\
    \hspace{12pt}\textcolor{PredNeutral}{\textit{+ HSR}}
      & \predresult{22pt}{26pt}{\textbf{61.00}}{\textcolor{PredGain}{$\mathbf{+1.00}$}} & \predresult{22pt}{26pt}{68.33}{\textcolor{PredNeutral}{$0.00$}} & \predresult{30pt}{35pt}{\textbf{67.48}}{\textcolor{PredGain}{$\mathbf{+1.08}$}} & \textcolor{PredGain}{\textbf{0.082}} & \predresult{22pt}{26pt}{\textbf{59.67}}{\textcolor{PredGain}{$\mathbf{+1.34}$}} \\
    \addlinespace[2.5pt]
    \hspace{4pt}\textbf{DINO-Foresight}$^{+}$~\cite{karypidis2025dinofore}
      & \predbase{22pt}{26pt}{76.67} & \predbase{22pt}{26pt}{81.00} & \predbase{30pt}{35pt}{88.96} & 0.004 & \predbase{22pt}{26pt}{76.33} \\
    \hspace{12pt}\textcolor{PredNeutral}{\textit{+ HSR}}
      & \predresult{22pt}{26pt}{76.67}{\textcolor{PredNeutral}{$0.00$}} & \predresult{22pt}{26pt}{\textbf{81.33}}{\textcolor{PredGain}{$\mathbf{+0.33}$}} & \predresult{30pt}{35pt}{\textbf{89.41}}{\textcolor{PredGain}{$\mathbf{+0.45}$}} & \textcolor{PredGain}{\textbf{0.000}} & \predresult{22pt}{26pt}{\textbf{76.67}}{\textcolor{PredGain}{$\mathbf{+0.34}$}} \\
    \addlinespace[2.5pt]
    \hspace{4pt}\textbf{V-JEPA 2 (ViT-G)}~\cite{assran2025vjepa2}
      & \predbase{22pt}{26pt}{97.00} & \predbase{22pt}{26pt}{97.00} & \predbase{30pt}{35pt}{99.79} & 0.034 & \predbase{22pt}{26pt}{95.33} \\
    \hspace{12pt}\textcolor{PredNeutral}{\textit{+ HSR}}
      & \predresult{22pt}{26pt}{\textbf{97.33}}{\textcolor{PredGain}{$\mathbf{+0.33}$}} & \predresult{22pt}{26pt}{97.00}{\textcolor{PredNeutral}{$0.00$}} & \predresult{30pt}{35pt}{99.79}{\textcolor{PredNeutral}{$0.00$}} & \textcolor{PredNeutral}{0.034} & \predresult{22pt}{26pt}{\textbf{95.67}}{\textcolor{PredGain}{$\mathbf{+0.34}$}} \\
    \addlinespace[2.5pt]
    \hspace{4pt}\textbf{V-JEPA 2 (ViT-L)}~\cite{assran2025vjepa2}
      & \predbase{22pt}{26pt}{95.67} & \predbase{22pt}{26pt}{96.33} & \predbase{30pt}{35pt}{99.40} & 0.021 & \predbase{22pt}{26pt}{94.67} \\
    \hspace{12pt}\textcolor{PredNeutral}{\textit{+ HSR}}
      & \predresult{22pt}{26pt}{\textbf{96.00}}{\textcolor{PredGain}{$\mathbf{+0.33}$}} & \predresult{22pt}{26pt}{96.33}{\textcolor{PredNeutral}{$0.00$}} & \predresult{30pt}{35pt}{\textbf{99.51}}{\textcolor{PredGain}{$\mathbf{+0.11}$}} & \textcolor{PredLoss}{0.028} & \predresult{22pt}{26pt}{94.67}{\textcolor{PredNeutral}{$0.00$}} \\
    \addlinespace[2.5pt]
    \hspace{4pt}\textbf{DDLP}~\cite{daniel2024ddlp}
      & \predbase{22pt}{26pt}{61.00} & \predbase{22pt}{26pt}{59.67} & \predbase{30pt}{35pt}{64.73} & 0.137 & \predbase{22pt}{26pt}{57.33} \\
    \hspace{12pt}\textcolor{PredNeutral}{\textit{+ HSR}}
      & \predresult{22pt}{26pt}{\textbf{62.00}}{\textcolor{PredGain}{$\mathbf{+1.00}$}} & \predresult{22pt}{26pt}{59.33}{\textcolor{PredLoss}{$-0.34$}} & \predresult{30pt}{35pt}{\textbf{64.79}}{\textcolor{PredGain}{$\mathbf{+0.06}$}} & \textcolor{PredLoss}{0.162} & \predresult{22pt}{26pt}{\textbf{58.00}}{\textcolor{PredGain}{$\mathbf{+0.67}$}} \\
    \addlinespace[2.5pt]
    \hspace{4pt}\textbf{SlotFormer}~\cite{wu2023slotformer}
      & \predbase{22pt}{26pt}{72.33} & \predbase{22pt}{26pt}{82.00} & \predbase{30pt}{35pt}{81.41} & 0.111 & \predbase{22pt}{26pt}{70.33} \\
    \hspace{12pt}\textcolor{PredNeutral}{\textit{+ HSR}}
      & \predresult{22pt}{26pt}{\textbf{75.33}}{\textcolor{PredGain}{$\mathbf{+3.00}$}} & \predresult{22pt}{26pt}{\textbf{83.33}}{\textcolor{PredGain}{$\mathbf{+1.33}$}} & \predresult{30pt}{35pt}{\textbf{82.92}}{\textcolor{PredGain}{$\mathbf{+1.51}$}} & \textcolor{PredGain}{\textbf{0.084}} & \predresult{22pt}{26pt}{\textbf{73.33}}{\textcolor{PredGain}{$\mathbf{+3.00}$}} \\
    \addlinespace[2.5pt]
    \hspace{4pt}\textbf{G-SWM}~\cite{lin2020gswm}
      & \predbase{22pt}{26pt}{60.00} & \predbase{22pt}{26pt}{60.33} & \predbase{30pt}{35pt}{64.59} & 0.106 & \predbase{22pt}{26pt}{57.33} \\
    \hspace{12pt}\textcolor{PredNeutral}{\textit{+ HSR}}
      & \predresult{22pt}{26pt}{\textbf{60.67}}{\textcolor{PredGain}{$\mathbf{+0.67}$}} & \predresult{22pt}{26pt}{\textbf{60.67}}{\textcolor{PredGain}{$\mathbf{+0.34}$}} & \predresult{30pt}{35pt}{\textbf{64.68}}{\textcolor{PredGain}{$\mathbf{+0.09}$}} & \textcolor{PredLoss}{0.122} & \predresult{22pt}{26pt}{\textbf{58.00}}{\textcolor{PredGain}{$\mathbf{+0.67}$}} \\
    \bottomrule
  \end{tabular}
  \par\vspace{5pt}
  \begin{tabular}{@{}lccccc@{}}
    \toprule
    \multicolumn{6}{@{}l@{}}{\predband{Interaction Evolution (IE)}} \\
    \midrule
    \predcell{0.24}{l}{\hspace{4pt}Model}
    & \predcell{0.155}{c}{PairAcc$\uparrow$}
    & \predcell{0.155}{c}{VSA$\uparrow$}
    & \predcell{0.18}{c}{AUC$\uparrow$}
    & \predcell{0.11}{c}{Loc.\ MAE$\downarrow$}
    & \predcell{0.16}{c}{{IE$\uparrow$}} \\
    \midrule
    \hspace{4pt}\textbf{VideoMAE-V2}~\cite{wang2023videomaev2}
      & \predbase{22pt}{26pt}{48.33} & \predbase{22pt}{26pt}{60.00} & \predbase{30pt}{35pt}{41.34} & 0.248 & \predbase{22pt}{26pt}{42.33} \\
    \hspace{12pt}\textcolor{PredNeutral}{\textit{+ HSR}}
      & \predresult{22pt}{26pt}{\textbf{49.33}}{\textcolor{PredGain}{$\mathbf{+1.00}$}} & \predresult{22pt}{26pt}{59.00}{\textcolor{PredLoss}{$-1.00$}} & \predresult{30pt}{35pt}{\textbf{43.35}}{\textcolor{PredGain}{$\mathbf{+2.01}$}} & \textcolor{PredLoss}{0.257} & \predresult{22pt}{26pt}{\textbf{43.33}}{\textcolor{PredGain}{$\mathbf{+1.00}$}} \\
    \addlinespace[2.5pt]
    \hspace{4pt}\textbf{OCVPSeq}~\cite{villar2023ocvp}
      & \predbase{22pt}{26pt}{37.67} & \predbase{22pt}{26pt}{50.00} & \predbase{30pt}{35pt}{35.67} & 0.509 & \predbase{22pt}{26pt}{29.67} \\
    \hspace{12pt}\textcolor{PredNeutral}{\textit{+ HSR}}
      & \predresult{22pt}{26pt}{\textbf{38.00}}{\textcolor{PredGain}{$\mathbf{+0.33}$}} & \predresult{22pt}{26pt}{50.00}{\textcolor{PredNeutral}{$0.00$}} & \predresult{30pt}{35pt}{35.64}{\textcolor{PredLoss}{$-0.03$}} & \textcolor{PredGain}{\textbf{0.504}} & \predresult{22pt}{26pt}{\textbf{30.00}}{\textcolor{PredGain}{$\mathbf{+0.33}$}} \\
    \addlinespace[2.5pt]
    \hspace{4pt}\textbf{SAVi}~\cite{kipf2022savi}
      & \predbase{22pt}{26pt}{36.00} & \predbase{22pt}{26pt}{49.67} & \predbase{30pt}{35pt}{35.75} & 0.449 & \predbase{22pt}{26pt}{28.33} \\
    \hspace{12pt}\textcolor{PredNeutral}{\textit{+ HSR}}
      & \predresult{22pt}{26pt}{36.00}{\textcolor{PredNeutral}{$0.00$}} & \predresult{22pt}{26pt}{49.67}{\textcolor{PredNeutral}{$0.00$}} & \predresult{30pt}{35pt}{\textbf{35.76}}{\textcolor{PredGain}{$\mathbf{+0.01}$}} & \textcolor{PredNeutral}{0.449} & \predresult{22pt}{26pt}{28.33}{\textcolor{PredNeutral}{$0.00$}} \\
    \addlinespace[2.5pt]
    \hspace{4pt}\textbf{DINO-Foresight}$^{+}$~\cite{karypidis2025dinofore}
      & \predbase{22pt}{26pt}{34.33} & \predbase{22pt}{26pt}{53.67} & \predbase{30pt}{35pt}{29.62} & 0.525 & \predbase{22pt}{26pt}{23.33} \\
    \hspace{12pt}\textcolor{PredNeutral}{\textit{+ HSR}}
      & \predresult{22pt}{26pt}{34.33}{\textcolor{PredNeutral}{$0.00$}} & \predresult{22pt}{26pt}{53.67}{\textcolor{PredNeutral}{$0.00$}} & \predresult{30pt}{35pt}{\textbf{29.63}}{\textcolor{PredGain}{$\mathbf{+0.01}$}} & \textcolor{PredNeutral}{0.525} & \predresult{22pt}{26pt}{23.33}{\textcolor{PredNeutral}{$0.00$}} \\
    \addlinespace[2.5pt]
    \hspace{4pt}\textbf{V-JEPA 2 (ViT-G)}~\cite{assran2025vjepa2}
      & \predbase{22pt}{26pt}{59.67} & \predbase{22pt}{26pt}{69.00} & \predbase{30pt}{35pt}{64.06} & 0.067 & \predbase{22pt}{26pt}{57.67} \\
    \hspace{12pt}\textcolor{PredNeutral}{\textit{+ HSR}}
      & \predresult{22pt}{26pt}{\textbf{60.33}}{\textcolor{PredGain}{$\mathbf{+0.66}$}} & \predresult{22pt}{26pt}{\textbf{71.67}}{\textcolor{PredGain}{$\mathbf{+2.67}$}} & \predresult{30pt}{35pt}{\textbf{64.07}}{\textcolor{PredGain}{$\mathbf{+0.01}$}} & \textcolor{PredGain}{\textbf{0.044}} & \predresult{22pt}{26pt}{\textbf{59.00}}{\textcolor{PredGain}{$\mathbf{+1.33}$}} \\
    \addlinespace[2.5pt]
    \hspace{4pt}\textbf{V-JEPA 2 (ViT-L)}~\cite{assran2025vjepa2}
      & \predbase{22pt}{26pt}{46.00} & \predbase{22pt}{26pt}{55.67} & \predbase{30pt}{35pt}{55.19} & 0.116 & \predbase{22pt}{26pt}{43.33} \\
    \hspace{12pt}\textcolor{PredNeutral}{\textit{+ HSR}}
      & \predresult{22pt}{26pt}{\textbf{48.00}}{\textcolor{PredGain}{$\mathbf{+2.00}$}} & \predresult{22pt}{26pt}{\textbf{57.00}}{\textcolor{PredGain}{$\mathbf{+1.33}$}} & \predresult{30pt}{35pt}{\textbf{55.31}}{\textcolor{PredGain}{$\mathbf{+0.12}$}} & \textcolor{PredLoss}{0.125} & \predresult{22pt}{26pt}{\textbf{45.00}}{\textcolor{PredGain}{$\mathbf{+1.67}$}} \\
    \addlinespace[2.5pt]
    \hspace{4pt}\textbf{DDLP}~\cite{daniel2024ddlp}
      & \predbase{22pt}{26pt}{35.33} & \predbase{22pt}{26pt}{52.67} & \predbase{30pt}{35pt}{30.64} & 0.346 & \predbase{22pt}{26pt}{32.00} \\
    \hspace{12pt}\textcolor{PredNeutral}{\textit{+ HSR}}
      & \predresult{22pt}{26pt}{\textbf{37.33}}{\textcolor{PredGain}{$\mathbf{+2.00}$}} & \predresult{22pt}{26pt}{\textbf{53.33}}{\textcolor{PredGain}{$\mathbf{+0.66}$}} & \predresult{30pt}{35pt}{\textbf{30.93}}{\textcolor{PredGain}{$\mathbf{+0.29}$}} & \textcolor{PredLoss}{0.373} & \predresult{22pt}{26pt}{\textbf{33.33}}{\textcolor{PredGain}{$\mathbf{+1.33}$}} \\
    \addlinespace[2.5pt]
    \hspace{4pt}\textbf{SlotFormer}~\cite{wu2023slotformer}
      & \predbase{22pt}{26pt}{54.33} & \predbase{22pt}{26pt}{59.33} & \predbase{30pt}{35pt}{52.42} & 0.562 & \predbase{22pt}{26pt}{42.00} \\
    \hspace{12pt}\textcolor{PredNeutral}{\textit{+ HSR}}
      & \predresult{22pt}{26pt}{\textbf{55.00}}{\textcolor{PredGain}{$\mathbf{+0.67}$}} & \predresult{22pt}{26pt}{58.67}{\textcolor{PredLoss}{$-0.66$}} & \predresult{30pt}{35pt}{49.79}{\textcolor{PredLoss}{$-2.63$}} & \textcolor{PredGain}{\textbf{0.552}} & \predresult{22pt}{26pt}{41.67}{\textcolor{PredLoss}{$-0.33$}} \\
    \addlinespace[2.5pt]
    \hspace{4pt}\textbf{G-SWM}~\cite{lin2020gswm}
      & \predbase{22pt}{26pt}{57.33} & \predbase{22pt}{26pt}{54.67} & \predbase{30pt}{35pt}{57.12} & 0.407 & \predbase{22pt}{26pt}{44.67} \\
    \hspace{12pt}\textcolor{PredNeutral}{\textit{+ HSR}}
      & \predresult{22pt}{26pt}{\textbf{58.67}}{\textcolor{PredGain}{$\mathbf{+1.34}$}} & \predresult{22pt}{26pt}{\textbf{55.33}}{\textcolor{PredGain}{$\mathbf{+0.66}$}} & \predresult{30pt}{35pt}{\textbf{57.51}}{\textcolor{PredGain}{$\mathbf{+0.39}$}} & \textcolor{PredLoss}{0.410} & \predresult{22pt}{26pt}{\textbf{45.67}}{\textcolor{PredGain}{$\mathbf{+1.00}$}} \\
    \bottomrule
  \end{tabular}
  \end{minipage}
    \par\smallskip
  \begin{minipage}{0.94\textwidth}
    \footnotesize
    All values are percentages except Loc.\ MAE. Parentheses show the change after applying HSR. Bold green marks improvement, and red marks degradation. $^{+}$ Diagnostic only (baseline and HSR); see supplementary material.
  \end{minipage}
\end{table*}

\begin{table*}[t]
  \centering
  \begin{minipage}[t]{0.477\textwidth}
    \captionsetup{position=top,skip=3pt}
    \caption{\textbf{SP results for generative world models (\%).}}
    \label{tab:state_persistence}
    \centering
    \footnotesize
    \setlength{\tabcolsep}{1pt}
    \renewcommand{\arraystretch}{0.9}
    \begin{tabular*}{\linewidth}{@{\extracolsep{\fill}}lcccc@{}}
      \toprule
      Model & PA & AC & TC & SP \\
      \midrule
      \multicolumn{5}{@{}l}{\textit{Open-source models}} \\
      Wan2.2~\cite{wan2025}
        & \textbf{38.67} & \textbf{69.00} & 52.33 & 29.00 \\
      HunyuanVideo~\cite{wu2025hunyuanvideo15technicalreport}
        & 24.33 & 60.00 & 51.33 & 20.33 \\
      CogVideoX1.5-5B~\cite{yang2024cogvideox}
        & 16.67 & 30.33 & 24.67 & 12.67 \\
      SkyReels-V2~\cite{chen2025skyreelsv2}
        & 28.33 & 54.67 & 48.33 & 20.67 \\
      LTX-Video~\cite{hacohen2024ltxvideo}
        & 13.00 & 15.67 & 11.33 & 6.00 \\
      Alice~\cite{xiaoyu2026alicev1distillationenhancedvideo}
        & 37.00 & 57.33 & \textbf{52.67} & \textbf{29.67} \\
      \midrule
      \multicolumn{5}{@{}l}{\textit{Closed-source models}} \\
      Jimeng3.0~\cite{jimeng30official}
        & 44.67 & 76.67 & 56.33 & 33.33 \\
      Kling~3.0~\cite{klingofficial}
        & \textbf{60.33} & \textbf{83.67}
        & \textbf{69.00} & \textbf{44.00} \\
      Hailuo2.3~\cite{hailuo23official}
        & 45.00 & 69.33 & 54.33 & 31.67 \\
      \midrule
      \multicolumn{5}{@{}l}{\textit{With our method}} \\[3pt]

      Wan2.2 + HSR
        & \textbf{38.67}
        & \textbf{69.67}
        & \textbf{54.33}
        & \textbf{31.33} \\[-1pt]
        & & {\scriptsize (+0.67)}
          & {\scriptsize (+2.00)}
          & {\scriptsize (+2.33)} \\[4pt]

      SkyReels-V2 + HSR
        & 28.33 & 55.33 & 49.67 & 22.33 \\[-1pt]
        & & {\scriptsize (+0.66)}
          & {\scriptsize (+1.34)}
          & {\scriptsize (+1.66)} \\[4pt]

      Alice + HSR
        & 37.00 & 58.33 & 53.67 & 31.00 \\[-1pt]
        & & {\scriptsize (+1.00)}
          & {\scriptsize (+1.00)}
          & {\scriptsize (+1.33)} \\[2pt]

      \bottomrule
    \end{tabular*}
    \par\smallskip
    \centering\fontsize{7.5pt}{9pt}\selectfont
    PA: Prompt Adherence; AC: Appearance Consistency;
    TC: Trajectory Consistency; SP: State Persistence, which
    requires PA, AC, and TC to pass.
  \end{minipage}
  \hfill
  \begin{minipage}[t]{0.477\textwidth}
    \captionsetup{position=top,skip=3pt}
    \caption{\textbf{IE results for generative world models (\%).}}
    \label{tab:interaction_evolution}
    \centering
    \footnotesize
    \setlength{\tabcolsep}{1pt}
    \renewcommand{\arraystretch}{0.9}
    \begin{tabular*}{\linewidth}{@{\extracolsep{\fill}}lcccc@{}}
      \toprule
      Model & PA & MC & IC & IE \\
      \midrule
      \multicolumn{5}{@{}l}{\textit{Open-source models}} \\
      Wan2.2~\cite{wan2025}
        & \textbf{42.00} & \textbf{47.67}
        & \textbf{28.67} & 16.33 \\
      HunyuanVideo~\cite{wu2025hunyuanvideo15technicalreport}
        & 26.33 & 31.67 & 24.67 & 12.33 \\
      CogVideoX1.5-5B~\cite{yang2024cogvideox}
        & 17.67 & 20.67 & 12.67 & 6.00 \\
      SkyReels-V2~\cite{chen2025skyreelsv2}
        & 35.00 & 40.67 & 25.67 & 16.67 \\
      LTX-Video~\cite{hacohen2024ltxvideo}
        & 12.33 & 9.67 & 7.00 & 4.33 \\
      Alice~\cite{xiaoyu2026alicev1distillationenhancedvideo}
        & 39.67 & 40.33 & 28.33 & \textbf{19.00} \\
      \midrule
      \multicolumn{5}{@{}l}{\textit{Closed-source models}} \\
      Jimeng3.0~\cite{jimeng30official}
        & 43.33 & 38.33 & 25.00 & 21.33 \\
      Kling~3.0~\cite{klingofficial}
        & \textbf{70.33} & \textbf{59.67}
        & \textbf{44.00} & \textbf{32.33} \\
      Hailuo2.3~\cite{hailuo23official}
        & 49.00 & 48.67 & 33.33 & 24.33 \\
    \midrule
    \multicolumn{5}{@{}l}{\textit{With our method}} \\[3pt]

    Wan2.2 + HSR
      & \textbf{42.00}
      & \textbf{48.67}
      & \textbf{29.67}
      & 17.33 \\[-1pt]
      & & {\scriptsize (+1.00)}
        & {\scriptsize (+1.00)}
        & {\scriptsize (+1.00)} \\[4pt]

    SkyReels-V2 + HSR
      & 35.00 & 42.00 & 27.00 & 18.00 \\[-1pt]
      & & {\scriptsize (+1.33)}
        & {\scriptsize (+1.33)}
        & {\scriptsize (+1.33)} \\[4pt]

    Alice + HSR
      & 39.67 & 41.00 & 29.00 & \textbf{19.67} \\[-1pt]
      & & {\scriptsize (+0.67)}
        & {\scriptsize (+0.67)}
        & {\scriptsize (+0.67)} \\[2pt]

    \bottomrule
    \end{tabular*}
    \par\smallskip
    \centering\fontsize{7.5pt}{9pt}\selectfont
    PA: Prompt Adherence; MC: Motion Consistency;
    IC: Interaction Consistency; IE: Interaction Evolution,
    which requires PA, MC, and IC to pass.
  \end{minipage}
  \par\smallskip
  \raggedright\footnotesize
\end{table*}

\section{Experiments}
\subsection{Experimental Setup}
\label{sec:settings}

We evaluate nine predictive models that predict in pixel, latent-feature, or object-slot space, and nine generative models, including six open-source and three closed-source models. Each predictive model receives only the frames before the violation onset, and its errors are measured in its output space as described in Sec.~\ref{sec:evaluation-criteria}. Each generative model generates one video for each of the 600 prompts, and every video is judged by three trained annotators. The full model list and implementation details are given in the \textbf{supplementary material}.

\subsection{Results on PhyEvo-Bench}
\label{sec:main-results}
\noindent\textbf{Results for predictive world models.} We evaluate models on the SP and IE criteria of PhyEvo-Bench, with quantitative results reported in Tab.~\ref{tab:predictive_results}. V-JEPA~2 exhibits the strongest baseline performance, with its ViT-G and ViT-L variants achieving SP 95.33\% and 94.67\%, respectively. However, even V-JEPA~2 (ViT-G) reaches only 57.67\% on IE. Most other predictive models also score much lower on IE than on SP, and their Loc.\ MAE also rises on IE, indicating less accurate localization of interaction-related violations. We conjecture that this is because, during interaction, the model must infer the state evolution induced by the interaction based on the object's motion and attributes. Training solely on prediction error may not explicitly constrain the underlying dynamics, so predictions during interaction can diverge from the true state evolution. This suggests that current models mainly rely on continuing the motion they have observed and struggle to simulate how an interaction changes object states, which a world model needs for applications such as planning.

\noindent\textbf{Results for generative world models.} We evaluate models with human judgments on each metric, with SP and IE results reported in Tabs.~\ref{tab:state_persistence} and~\ref{tab:interaction_evolution}. Closed-source models outperform open-source models on both criteria, and Kling~3.0 performs best, achieving 44.00\% on SP and 32.33\% on IE. On SP, it exceeds the strongest open-source model, Alice, by 14.33 percentage points. Even so, Kling~3.0 reaches only 69.00\% on trajectory consistency (TC), compared with 83.67\% on appearance consistency (AC). Likewise, it reaches only 44.00\% on interaction consistency (IC), which checks whether the response to interaction is plausible, compared with 59.67\% on motion consistency (MC), which checks whether the motion before interaction is coherent. Other generators show the same pattern, with lower TC than AC and lower IC than MC. We conjecture that this is because, after occlusion and during interaction, the model must infer the object's state from its earlier motion and the interaction conditions, and this state is determined by dynamics rather than visible in any single frame. Current models are trained to produce realistic frames and may not explicitly model the dynamics that drive changes in object states. In this case, a generator can keep object appearance unchanged, while its trajectory and its response to interaction diverge from the true state evolution. This suggests that current models can make each frame look right, but often struggle to make object states evolve according to dynamics, which is the core capability they lack as world models. Generated examples are provided in the \textbf{supplementary material}.

\noindent\textbf{Discussion. } Both model classes perform well when object states can be obtained from the observed history or earlier frames, but they fall short after occlusion and during interaction, where states are driven by underlying physical dynamics. Yet the core of a world model is to infer state evolution that cannot be directly observed. Advancing world models therefore depends less on improving visual realism or average prediction accuracy and more on learning how dynamics determine the evolution of object states.

\begin{figure}[t]
  \centering
  \captionsetup[subfigure]{hypcap=true,justification=centering}
  \begin{subfigure}[t]{0.5\linewidth}
    \centering
    \includegraphics[trim=0 0 297.5bp 0,clip,width=\linewidth]{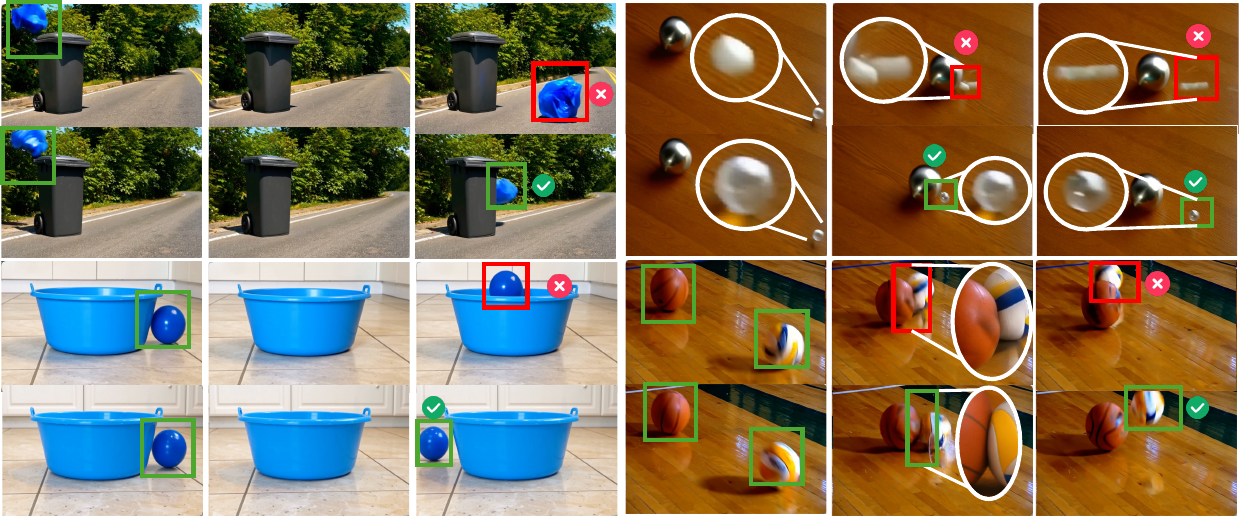}
    \caption{Rectifying states\protect\\after occlusion}
    \label{fig:hsr_iea}
  \end{subfigure}\hfill
  \begin{subfigure}[t]{0.5\linewidth}
    \centering
    \includegraphics[trim=297.5bp 0 0 0,clip,width=\linewidth]{figures/fig4.pdf}
    \caption{Rectifying states\protect\\before interaction}
    \label{fig:hsr_ieb}
  \end{subfigure}
  \caption{\textbf{Rectifying generated videos with HSR.} Each example compares the original (top) with HSR (bottom). \textbf{(a)} SP: HSR uses early states to rectify inconsistent states after occlusion. \textbf{(b)} IE: Rectifying states before interaction improves responses during and after interaction: rectifying the white ball's abnormal state restores a plausible interaction response, and rectifying the volleyball's trajectory restores a plausible interaction with the basketball.}

  \label{fig:hsr_ie}
  \vspace{-12pt}
\end{figure}

\subsection{Evaluation of History-Guided State Rectification on PhyEvo-Bench}
\label{sec:hsr-results}
We apply HSR to predictive and generative models and report results in Tabs.~\ref{tab:predictive_results}, \ref{tab:state_persistence}, and~\ref{tab:interaction_evolution}. For most models, HSR improves their ability to evolve object states on SP and IE. This is because some errors in later states arise when the model fails to maintain the states it obtained correctly. HSR rectifies these errors by constraining later states with each object's early states (Fig.~\ref{fig:hsr_iea}). The same holds for IE, because interaction outcomes build on the pre-interaction state. HSR rectifies this state, so the interaction starts from the correct state. As shown in Fig.~\ref{fig:hsr_ieb}, once the pre-interaction error is rectified, the response during and after the interaction can also become plausible. This shows some interaction failures occur because the object's state is wrong before interaction. The other failures cannot be resolved by early states, because they require knowing how interactions change object states, which the early states cannot provide. Physically plausible object-state evolution thus requires both maintaining earlier states and learning the changes caused by interactions. HSR offers a training-free way to improve the former, while the latter remains the key challenge that PhyEvo-Bench reveals for future world models.
\section{Conclusion}
\label{sec:conclusion}
In this paper, we present PhyEvo-Bench, a Physical State Evolution Benchmark for evaluating the physics evolution ability of world models. 
We first identify two key criteria for world models to evolve object states plausibly, i.e., State Persistence and Interaction Evolution. 
Guided by these two criteria, PhyEvo-Bench requires world models to generate criterion-related outputs and evaluates the physical plausibility of these outputs. 
Finally, we analyze the phenomena observed in pilot experiments and accordingly propose a training-free strategy, HSR, to rectify implausible states. 
Extensive experiments demonstrate that PhyEvo-Bench enables systematic and interpretable evaluation of world models’ physical state evolution, and that HSR improves most models, paving the way for more reliable and physically grounded world modeling. 


{
    \small
    \bibliographystyle{ieeenat_fullname}
    \bibliography{main}

@String(CVPR= {IEEE Conf. Comput. Vis. Pattern Recog.})

@String(ICCV= {Int. Conf. Comput. Vis.})

@String(ECCV= {Eur. Conf. Comput. Vis.})

@String(ICIP = {IEEE Int. Conf. Image Process.})

@String(ICLR = {Int. Conf. Learn. Represent.})

@String(CVPR  = {CVPR})

@String(ICCV  = {ICCV})

@String(ECCV  = {ECCV})

@String(ICIP  = {ICIP})

@String(ICLR  = {ICLR})

@inproceedings{ha2018worldmodels,
  author = {Ha, David and Schmidhuber, J{\"u}rgen},
  title = {Recurrent World Models Facilitate Policy Evolution},
  year = {2018},
  url = {https://papers.nips.cc/paper_files/paper/2018/hash/2de5d16682c3c35007e4e92982f1a2ba-Abstract.html},
  booktitle = {Advances in Neural Information Processing Systems},
  volume = {31}
}

@inproceedings{singh2021swb,
  author = {Singh, Gautam and Peri, Skand and Kim, Junghyun and Kim, Hyunseok and Ahn, Sungjin},
  title = {Structured World Belief for Reinforcement Learning in {POMDP}},
  booktitle = {Proceedings of the 38th International Conference on Machine Learning},
  series = {Proceedings of Machine Learning Research},
  volume = {139},
  pages = {9744--9755},
  publisher = {PMLR},
  year = {2021},
  url = {https://proceedings.mlr.press/v139/singh21a.html}
}

@article{assran2025vjepa2,
  author = {Assran, Mahmoud and Bardes, Adrien and Fan, David and Garrido, Quentin and Howes, Russell and Komeili, Mojtaba and Muckley, Matthew and Rizvi, Ammar and Roberts, Claire and Sinha, Koustuv and Zholus, Artem and Arnaud, Sergio and Gejji, Abha and Martin, Ada and Robert Hogan, Francois and Dugas, Daniel and Bojanowski, Piotr and Khalidov, Vasil and Labatut, Patrick and Massa, Francisco and Szafraniec, Marc and Krishnakumar, Kapil and Li, Yong and Ma, Xiaodong and Chandar, Sarath and Meier, Franziska and LeCun, Yann and Rabbat, Michael and Ballas, Nicolas},
  title = {{V-JEPA 2}: Self-Supervised Video Models Enable Understanding, Prediction and Planning},
  journal = {arXiv preprint arXiv:2506.09985},
  year = {2025},
  url = {https://arxiv.org/abs/2506.09985},
  doi = {10.48550/arXiv.2506.09985}
}

@inproceedings{zhou2025dinowm,
  author = {Zhou, Gaoyue and Pan, Hengkai and LeCun, Yann and Pinto, Lerrel},
  title = {{DINO-WM}: World Models on Pre-trained Visual Features enable Zero-shot Planning},
  booktitle = {Proceedings of the 42nd International Conference on Machine Learning},
  series = {Proceedings of Machine Learning Research},
  volume = {267},
  pages = {79115--79135},
  publisher = {PMLR},
  year = {2025},
  url = {https://proceedings.mlr.press/v267/zhou25t.html}
}

@inproceedings{yang2024unisim,
  author = {Yang, Sherry and Du, Yilun and Ghasemipour, Kamyar and Tompson, Jonathan and Kaelbling, Leslie and Schuurmans, Dale and Abbeel, Pieter},
  title = {Learning Interactive Real-World Simulators},
  booktitle = {International Conference on Learning Representations (ICLR)},
  year = {2024},
  url = {https://proceedings.iclr.cc/paper_files/paper/2024/hash/c4d66eae503694424123b93ac0fbaf17-Abstract-Conference.html},
  pages = {45210--45234}
}

@inproceedings{bruce2024genie,
  author = {Bruce, Jake and Dennis, Michael D and Edwards, Ashley and Parker-Holder, Jack and Shi, Yuge and Hughes, Edward and Lai, Matthew and Mavalankar, Aditi and Steigerwald, Richie and Apps, Chris and Aytar, Yusuf and Bechtle, Sarah Maria Elisabeth and Behbahani, Feryal and Chan, Stephanie C. Y. and Heess, Nicolas and Gonzalez, Lucy and Osindero, Simon and Ozair, Sherjil and Reed, Scott and Zhang, Jingwei and Zolna, Konrad and Clune, Jeff and Freitas, Nando De and Singh, Satinder and Rockt{\"a}schel, Tim},
  title = {{Genie}: Generative Interactive Environments},
  booktitle = {Proceedings of the 41st International Conference on Machine Learning},
  series = {Proceedings of Machine Learning Research},
  volume = {235},
  pages = {4603--4623},
  publisher = {PMLR},
  year = {2024},
  url = {https://proceedings.mlr.press/v235/bruce24a.html}
}

@article{garrido2025intuitive,
  author = {Garrido, Quentin and Ballas, Nicolas and Assran, Mahmoud and Bardes, Adrien and Najman, Laurent and Rabbat, Michael and Dupoux, Emmanuel and LeCun, Yann},
  title = {Intuitive physics understanding emerges from self-supervised pretraining on natural videos},
  journal = {arXiv preprint arXiv:2502.11831},
  year = {2025},
  url = {https://arxiv.org/abs/2502.11831},
  doi = {10.48550/arXiv.2502.11831}
}

@article{bordes2025intphys2,
  author = {Bordes, Florian and Garrido, Quentin and Kao, Justine T. and Williams, Adina and Rabbat, Michael and Dupoux, Emmanuel},
  title = {{IntPhys 2}: Benchmarking Intuitive Physics Understanding In Complex Synthetic Environments},
  journal = {arXiv preprint arXiv:2506.09849},
  year = {2025},
  url = {https://arxiv.org/abs/2506.09849},
  doi = {10.48550/arXiv.2506.09849}
}

@inproceedings{bear2021physion,
  author = {Bear, Daniel M. and Wang, Elias and Mrowca, Damian and Binder, Felix J. and Tung, Hsiao-Yu Fish and Pramod, R. T. and Holdaway, Cameron and Tao, Sirui and Smith, Kevin and Sun, Fan-Yun and Li, Fei-Fei and Kanwisher, Nancy and Tenenbaum, Joshua B. and Yamins, Daniel L. K. and Fan, Judith E.},
  title = {{Physion}: Evaluating Physical Prediction from Vision in Humans and Machines},
  booktitle = {Proceedings of the Neural Information Processing Systems Track on Datasets and Benchmarks},
  volume = {1},
  year = {2021},
  url = {https://datasets-benchmarks-proceedings.neurips.cc/paper_files/paper/2021/hash/d09bf41544a3365a46c9077ebb5e35c3-Abstract-round1.html}
}

@inproceedings{bansal2024videophy,
  author = {Bansal, Hritik and Lin, Zongyu and Xie, Tianyi and Zong, Zeshun and Yarom, Michal and Bitton, Yonatan and Jiang, Chenfanfu and Sun, Yizhou and Chang, Kai-Wei and Grover, Aditya},
  title = {{VideoPhy}: Evaluating Physical Commonsense for Video Generation},
  year = {2025},
  url = {https://proceedings.iclr.cc/paper_files/paper/2025/file/fce2d8a485746f76aac7b5650db2679d-Paper-Conference.pdf},
  booktitle = {International Conference on Learning Representations (ICLR)},
  pages = {102075--102121}
}

@inproceedings{bansal2025videophy2,
  author = {Bansal, Hritik and Peng, Clark and Bitton, Yonatan and Goldenberg, Roman and Grover, Aditya and Chang, Kai-Wei},
  title = {{VideoPhy-2}: A Challenging Action-Centric Physical Commonsense Evaluation in Video Generation},
  year = {2026},
  url = {https://proceedings.iclr.cc/paper_files/paper/2026/hash/c02f6a1d5c55e16db50d339dad905b4d-Abstract-Conference.html},
  booktitle = {International Conference on Learning Representations (ICLR)},
  pages = {118456--118470}
}

@article{he2025videoscore2,
  author = {He, Xuan and Jiang, Dongfu and Nie, Ping and Liu, Minghao and Jiang, Zhengxuan and Su, Mingyi and Ma, Wentao and Lin, Junru and Ye, Chun and Lu, Yi and Wu, Keming and Schneider, Benjamin and Do, Quy Duc and Li, Zhuofeng and Jia, Yiming and Zhang, Yuxuan and Cheng, Guo and Wang, Haozhe and Zhou, Wangchunshu and Lin, Qunshu and Zhang, Yuanxing and Zhang, Ge and Huang, Wenhao and Chen, Wenhu},
  title = {{VideoScore2}: Think Before You Score In Generated Video Evaluation},
  journal = {Transactions on Machine Learning Research},
  year = {2026},
  url = {https://openreview.net/forum?id=MpkVh4jH44}
}

@article{lin2026phyground,
  author = {Lin, Juyi and Akbari, Arash and He, Yumei and Zhao, Lin and Zhang, Haichao and Akbari, Arman and Xu, Xingchen and Lu, Zoe Y. and Nan, Enfu and Deng, Hokin and Yeh, Edmund and Ostadabbas, Sarah and Fu, Yun and Dy, Jennifer and Zhao, Pu and Wang, Yanzhi},
  title = {{PhyGround}: Benchmarking Physical Reasoning in Generative World Models},
  journal = {arXiv preprint arXiv:2605.10806},
  year = {2026},
  url = {https://arxiv.org/abs/2605.10806}
}

@inproceedings{wu2023slotformer,
  title = {{SlotFormer}: Unsupervised Visual Dynamics Simulation with Object-Centric Models},
  author = {Ziyi Wu and Nikita Dvornik and Klaus Greff and Thomas Kipf and Animesh Garg},
  booktitle = {International Conference on Learning Representations (ICLR)},
  year = {2023},
  url = {https://openreview.net/forum?id=TFbwV6I0VLg}
}

@article{intphys,
  author = {Ronan Riochet and Mario Ynocente Castro and Mathieu Bernard and Adam Lerer and Rob Fergus and V{\'e}ronique Izard and Emmanuel Dupoux},
  title = {{IntPhys 2019}: A Benchmark for Visual Intuitive Physics Understanding},
  journal = {IEEE Transactions on Pattern Analysis and Machine Intelligence},
  year = {2022},
  url = {https://ieeexplore.ieee.org/document/9442261/},
  volume = {44},
  number = {9},
  pages = {5016--5025},
  doi = {10.1109/TPAMI.2021.3083839}
}

@inproceedings{adept,
  author = {Kevin A. Smith and Lingjie Mei and Shunyu Yao and Jiajun Wu and Elizabeth Spelke and Joshua B. Tenenbaum and Tomer D. Ullman},
  title = {Modeling Expectation Violation in Intuitive Physics with Coarse Probabilistic Object Representations},
  booktitle = {Advances in Neural Information Processing Systems},
  volume = {32},
  year = {2019},
  url = {https://proceedings.neurips.cc/paper/2019/hash/e88f243bf341ded9b4ced444795c3f17-Abstract.html}
}

@article{t2vphysbench,
  author = {Xuyang Guo and Jiayan Huo and Zhenmei Shi and Zhao Song and Jiahao Zhang and Jiale Zhao},
  title = {{T2VPhysBench}: A First-Principles Benchmark for Physical Consistency in Text-to-Video Generation},
  journal = {arXiv preprint arXiv:2505.00337},
  year = {2025},
  url = {https://arxiv.org/abs/2505.00337}
}

@inproceedings{phyworldbench,
  author = {Jing Gu and Xian Liu and Yu Zeng and Ashwin Nagarajan and Fangrui Zhu and Daniel Hong and Yue Fan and Qianqi Yan and Kaiwen Zhou and Ming-Yu Liu and Xin Eric Wang},
  title = {{PhyWorldBench}: A Comprehensive Evaluation of Physical Realism in Text-to-Video Models},
  year = {2026},
  url = {https://openreview.net/forum?id=rlZeILv3fm},
  booktitle = {International Conference on Learning Representations (ICLR)},
  pages = {75130--75164}
}

@inproceedings{phygenbench,
  author = {Fanqing Meng and Jiaqi Liao and Xinyu Tan and Quanfeng Lu and Wenqi Shao and Kaipeng Zhang and Yu Cheng and Dianqi Li and Ping Luo},
  title = {Towards World Simulator: Crafting Physical Commonsense-Based Benchmark for Video Generation},
  year = {2025},
  url = {https://proceedings.mlr.press/v267/meng25c.html},
  booktitle = {Proceedings of the 42nd International Conference on Machine Learning},
  series = {Proceedings of Machine Learning Research},
  volume = {267},
  pages = {43781--43806},
  publisher = {PMLR}
}

@inproceedings{sanli2026physvidbench,
  author = {Enes Sanli and Baris Sarper Tezcan and Erkut Erdem and Aykut Erdem},
  title = {{PhysVidBench}: Language-Grounded Evaluation of Physical Commonsense in Text-to-Video Models},
  booktitle = {Findings of the Association for Computational Linguistics: EMNLP 2026},
  year = {2026},
  pages = {45311--45359},
  publisher = {Association for Computational Linguistics},
  doi = {10.18653/2026.findings-emnlp.2126},
  url = {https://aclanthology.org/2026.findings-emnlp.2126/}
}

@inproceedings{morpheus,
  author = {Antonios Tragoudaras and Chenyu Zhang and Daniil Cherniavskii and Antonios Vozikis and Thijmen Nijdam and Derck W. E. Prinzhorn and Mark Bodracska and Nicu Sebe and Andrii Zadaianchuk and Stratis Gavves},
  title = {Evaluating {Newtonian} Mechanics in Video Generative Models with Real Physical Systems},
  year = {2026},
  url = {https://proceedings.mlr.press/v306/tragoudaras26a.html},
  booktitle = {Proceedings of the 43rd International Conference on Machine Learning},
  series = {Proceedings of Machine Learning Research},
  volume = {306},
  pages = {121912--121951},
  publisher = {PMLR}
}

@inproceedings{tailor,
  author = {Bingxuan Li and Yining Hong and Cheng Qian and Hyeonjeong Ha and Jiateng Liu and Zhenhailong Wang and Yue Guo and Yunzhu Li and Heng Ji},
  title = {Trimming the Long-Tail of Visual World Modeling Evaluation},
  booktitle = {Advances in Neural Information Processing Systems},
  year = {2026},
  url = {https://nips.cc/virtual/2026/poster/139435}
}

@inproceedings{stevobench,
  author = {Ziqi Ma and Mengzhan Liufu and Georgia Gkioxari},
  title = {Out of Sight, Out of Mind? Evaluating State Evolution in Video World Models},
  booktitle = {Computer Vision -- ECCV 2026},
  year = {2026},
  series = {Lecture Notes in Computer Science},
  volume = {17054},
  pages = {129--146},
  publisher = {Springer},
  doi = {10.1007/978-3-032-37258-1_8},
  url = {https://link.springer.com/chapter/10.1007/978-3-032-37258-1_8}
}

@article{wrbench,
  author = {Jinpeng Lu and Dexu Zhu and Haoyuan Shi and Linghan Cai and Guo Tang and Yinda Chen and Jie Cao and Duyu Tang and Yi Zhang and Yong Dai and Xiaozhu Ju},
  title = {Current World Models Lack a Persistent State Core},
  journal = {arXiv preprint arXiv:2606.20545},
  year = {2026},
  url = {https://arxiv.org/abs/2606.20545}
}

@article{wan2025,
  title = {{Wan}: Open and Advanced Large-Scale Video Generative Models},
  author = {{Team Wan} and Ang Wang and Baole Ai and Bin Wen and Chaojie Mao and Chen-Wei Xie and Di Chen and Feiwu Yu and Haiming Zhao and Jianxiao Yang and Jianyuan Zeng and Jiayu Wang and Jingfeng Zhang and Jingren Zhou and Jinkai Wang and Jixuan Chen and Kai Zhu and Kang Zhao and Keyu Yan and Lianghua Huang and Mengyang Feng and Ningyi Zhang and Pandeng Li and Pingyu Wu and Ruihang Chu and Ruili Feng and Shiwei Zhang and Siyang Sun and Tao Fang and Tianxing Wang and Tianyi Gui and Tingyu Weng and Tong Shen and Wei Lin and Wei Wang and Wei Wang and Wenmeng Zhou and Wente Wang and Wenting Shen and Wenyuan Yu and Xianzhong Shi and Xiaoming Huang and Xin Xu and Yan Kou and Yangyu Lv and Yifei Li and Yijing Liu and Yiming Wang and Yingya Zhang and Yitong Huang and Yong Li and You Wu and Yu Liu and Yulin Pan and Yun Zheng and Yuntao Hong and Yupeng Shi and Yutong Feng and Zeyinzi Jiang and Zhen Han and Zhi-Fan Wu and Ziyu Liu},
  journal = {arXiv preprint arXiv:2503.20314},
  year = {2025},
  url = {https://arxiv.org/abs/2503.20314}
}

@article{chen2025skyreelsv2,
  title = {{SkyReels-V2}: Infinite-length Film Generative Model},
  author = {Guibin Chen and Dixuan Lin and Jiangping Yang and Chunze Lin and Junchen Zhu and Mingyuan Fan and Hao Zhang and Sheng Chen and Zheng Chen and Chengcheng Ma and Weiming Xiong and Wei Wang and Nuo Pang and Kang Kang and Zhiheng Xu and Yuzhe Jin and Yupeng Liang and Yubing Song and Peng Zhao and Boyuan Xu and Di Qiu and Debang Li and Zhengcong Fei and Yang Li and Yahui Zhou},
  journal = {arXiv preprint arXiv:2504.13074},
  year = {2025},
  url = {https://arxiv.org/abs/2504.13074}
}

@misc{wu2025hunyuanvideo15technicalreport,
      title={HunyuanVideo 1.5 Technical Report}, 
      author={Bing Wu and Chang Zou and Changlin Li and Duojun Huang and Fang Yang and Hao Tan and Jack Peng and Jianbing Wu and Jiangfeng Xiong and Jie Jiang and Linus and Patrol and Peizhen Zhang and Peng Chen and Penghao Zhao and Qi Tian and Songtao Liu and Weijie Kong and Weiyan Wang and Xiao He and Xin Li and Xinchi Deng and Xuefei Zhe and Yang Li and Yanxin Long and Yuanbo Peng and Yue Wu and Yuhong Liu and Zhenyu Wang and Zuozhuo Dai and Bo Peng and Coopers Li and Gu Gong and Guojian Xiao and Jiahe Tian and Jiaxin Lin and Jie Liu and Jihong Zhang and Jiesong Lian and Kaihang Pan and Lei Wang and Lin Niu and Mingtao Chen and Mingyang Chen and Mingzhe Zheng and Miles Yang and Qiangqiang Hu and Qi Yang and Qiuyong Xiao and Runzhou Wu and Ryan Xu and Rui Yuan and Shanshan Sang and Shisheng Huang and Siruis Gong and Shuo Huang and Weiting Guo and Xiang Yuan and Xiaojia Chen and Xiawei Hu and Wenzhi Sun and Xiele Wu and Xianshun Ren and Xiaoyan Yuan and Xiaoyue Mi and Yepeng Zhang and Yifu Sun and Yiting Lu and Yitong Li and You Huang and Yu Tang and Yixuan Li and Yuhang Deng and Yuan Zhou and Zhichao Hu and Zhiguang Liu and Zhihe Yang and Zilin Yang and Zhenzhi Lu and Zixiang Zhou and Zhao Zhong},
      year={2025},
      eprint={2511.18870},
      archivePrefix={arXiv},
      primaryClass={cs.CV},
      url={https://arxiv.org/abs/2511.18870}, 
}

@misc{xiaoyu2026alicev1distillationenhancedvideo,
      title={Alice v1: Distillation-Enhanced Video Generation Surpassing Closed-Source Models}, 
      author={Wang Xiaoyu and Phong Nguyen and Chen Zhao},
      year={2026},
      eprint={2605.08115},
      archivePrefix={arXiv},
      primaryClass={cs.GR},
      url={https://arxiv.org/abs/2605.08115}, 
}

@inproceedings{yang2024cogvideox,
  title = {{CogVideoX}: Text-to-Video Diffusion Models with An Expert Transformer},
  author = {Yang, Zhuoyi and Teng, Jiayan and Zheng, Wendi and Ding, Ming and Huang, Shiyu and Xu, Jiazheng and Yang, Yuanming and Hong, Wenyi and Zhang, Xiaohan and Feng, Guanyu and Yin, Da and Zhang, Yuxuan and Wang, Weihan and Cheng, Yean and Xu, Bin and Gu, Xiaotao and Dong, Yuxiao and Tang, Jie},
  booktitle = {International Conference on Learning Representations (ICLR)},
  year = {2025},
  pages = {83048--83077},
  url = {https://openreview.net/forum?id=LQzN6TRFg9}
}

@article{hacohen2024ltxvideo,
  title = {{LTX-Video}: Realtime Video Latent Diffusion},
  author = {HaCohen, Yoav and Chiprut, Nisan and Brazowski, Benny and Shalem, Daniel and Moshe, Dudu and Richardson, Eitan and Levin, Eran and Shiran, Guy and Zabari, Nir and Gordon, Ori and Panet, Poriya and Weissbuch, Sapir and Kulikov, Victor and Bitterman, Yaki and Melumian, Zeev and Bibi, Ofir},
  journal = {arXiv preprint arXiv:2501.00103},
  year = {2024},
  url = {https://arxiv.org/abs/2501.00103}
}

@misc{jimeng30official,
  author = {{Volcengine}},
  title = {{Jimeng AI}: Video Generation 3.0 ({720P}) {API} Documentation},
  howpublished = {\url{https://docs.volcengine.com/docs/jimeng-ai/jimeng-ai-video-generation-30720-p-interface-documentation?lang=zh}},
  note = {Official API documentation; Accessed: 2026-11-17; \href{https://web.archive.org/web/20261117064644/https://docs.volcengine.com/docs/jimeng-ai/jimeng-ai-video-generation-30720-p-interface-documentation?lang=zh}{Archived version (2026-11-17)}},
  year = {2026}
}

@misc{klingofficial,
  author = {{Kuaishou Technology}},
  title = {{Kling VIDEO 3.0} Model User Guide},
  howpublished = {\url{https://kling.ai/quickstart/klingai-video-3-model-user-guide}},
  note = {Official model guide; Accessed: 2026-11-17; \href{https://web.archive.org/web/20261117064602/https://kling.ai/quickstart/klingai-video-3-model-user-guide}{Archived version (2026-11-17)}},
  year = {2026}
}

@article{guan2026physrepair,
  title = {Agentic Physics-Grounded Video Generation via Memory-Augmented In-Context Reasoning},
  author = {Guan, Xikang and Yang, Shaocong and Bao, Yanqi and Wang, Can and Gu, Zheng and Chen, Zhengqing and Chen, Kai and Huo, Jing and Gao, Yang},
  journal = {arXiv preprint arXiv:2610.23677},
  year = {2026},
  url = {https://arxiv.org/abs/2610.23677}
}

@inproceedings{sam3,
  title = {{SAM 3}: Segment Anything with Concepts},
  author = {Carion, Nicolas and Gustafson, Laura and Hu, Yuan-Ting and Debnath, Shoubhik and Hu, Ronghang and Suris Coll-Vinent, Didac and Ryali, Chaitanya and Alwala, Kalyan Vasudev and Khedr, Haitham and Huang, Andrew and Lei, Jie and Ma, Tengyu and Guo, Baishan and Kalla, Arpit and Marks, Markus and Greer, Joseph and Wang, Meng and Sun, Peize and R{\"a}dle, Roman and Afouras, Triantafyllos and Mavroudi, Effrosyni and Xu, Katherine and Wu, Tsung-Han and Zhou, Yu and Momeni, Liliane and Hazra, Rishi and Ding, Shuangrui and Vaze, Sagar and Porcher, Francois and Li, Feng and Li, Siyuan and Kamath, Aishwarya and Cheng, Ho Kei and Doll{\'a}r, Piotr and Ravi, Nikhila and Saenko, Kate and Zhang, Pengchuan and Feichtenhofer, Christoph},
  year = {2026},
  url = {https://proceedings.iclr.cc/paper_files/paper/2026/hash/e0982cbc81401df3430ee1ff780dc7a2-Abstract-Conference.html},
  booktitle = {International Conference on Learning Representations (ICLR)},
  pages = {138846--138923}
}

@inproceedings{myriad,
  title = {Envisioning the Future, One Step at a Time},
  author = {Baumann, Stefan Andreas and Wiese, Jannik and Martorella, Tommaso and Kalayeh, Mahdi M. and Ommer, Bj{\"o}rn},
  booktitle = {Proceedings of the IEEE/CVF Conference on Computer Vision and Pattern Recognition (CVPR)},
  month = jun,
  year = {2026},
  pages = {6823--6836},
  url = {https://openaccess.thecvf.com/content/CVPR2026/html/Baumann_Envisioning_the_Future_One_Step_at_a_Time_CVPR_2026_paper.html}
}

@misc{hailuo23official,
  author = {{MiniMax}},
  title = {{MiniMax Hailuo 2.3}: A New Level of Complex Video Performance \& Media Agent},
  howpublished = {\url{https://www.minimax.io/news/minimax-hailuo-23}},
  year = {2025},
  note = {Official announcement, October 28, 2025; Accessed: 2026-11-17; \href{https://web.archive.org/web/20261117064010/https://www.minimax.io/news/minimax-hailuo-23}{Archived version (2026-11-17)}}
}

@inproceedings{bengio2015scheduled,
  author = {Bengio, Samy and Vinyals, Oriol and Jaitly, Navdeep and Shazeer, Noam},
  title = {Scheduled Sampling for Sequence Prediction with Recurrent Neural Networks},
  booktitle = {Advances in Neural Information Processing Systems},
  volume = {28},
  pages = {1171--1179},
  year = {2015},
  publisher = {Curran Associates, Inc.},
  url = {https://proceedings.neurips.cc/paper_files/paper/2015/hash/e995f98d56967d946471af29d7bf99f1-Abstract.html}
}

@article{simon2010kalman,
  author = {Simon, Dan},
  title = {{Kalman} filtering with state constraints: a survey of linear and nonlinear algorithms},
  journal = {IET Control Theory \& Applications},
  volume = {4},
  number = {8},
  pages = {1303--1318},
  year = {2010},
  doi = {10.1049/iet-cta.2009.0032},
  url = {https://doi.org/10.1049/iet-cta.2009.0032}
}

@inproceedings{wang2023videomaev2,
  author = {Wang, Limin and Huang, Bingkun and Zhao, Zhiyu and Tong, Zhan and He, Yinan and Wang, Yi and Wang, Yali and Qiao, Yu},
  title = {{VideoMAE V2}: Scaling Video Masked Autoencoders With Dual Masking},
  booktitle = {Proceedings of the IEEE/CVF Conference on Computer Vision and Pattern Recognition (CVPR)},
  year = {2023},
  pages = {14549--14560},
  url = {https://openaccess.thecvf.com/content/CVPR2023/html/Wang_VideoMAE_V2_Scaling_Video_Masked_Autoencoders_With_Dual_Masking_CVPR_2023_paper.html}
}

@inproceedings{villar2023ocvp,
  author = {Villar-Corrales, Angel and Wahdan, Ismail and Behnke, Sven},
  title = {Object-Centric Video Prediction Via Decoupling of Object Dynamics and Interactions},
  booktitle = {IEEE International Conference on Image Processing (ICIP)},
  year = {2023},
  pages = {570--574},
  doi = {10.1109/ICIP49359.2023.10222810},
  url = {https://doi.org/10.1109/ICIP49359.2023.10222810}
}

@inproceedings{kipf2022savi,
  author = {Kipf, Thomas and Elsayed, Gamaleldin Fathy and Mahendran, Aravindh and Stone, Austin and Sabour, Sara and Heigold, Georg and Jonschkowski, Rico and Dosovitskiy, Alexey and Greff, Klaus},
  title = {Conditional Object-Centric Learning from Video},
  booktitle = {International Conference on Learning Representations (ICLR)},
  year = {2022},
  url = {https://openreview.net/forum?id=aD7uesX1GF_}
}

@inproceedings{karypidis2025dinofore,
  author = {Karypidis, Efstathios and Kakogeorgiou, Ioannis and Gidaris, Spyridon and Komodakis, Nikos},
  title = {{DINO-Foresight}: Looking into the Future with {DINO}},
  booktitle = {Advances in Neural Information Processing Systems},
  volume = {38},
  year = {2025},
  pages = {163779--163811},
  doi = {10.52202/085713-5466},
  url = {https://proceedings.neurips.cc/paper_files/paper/2025/hash/efaca9631eb6bd5df8f6761c5d9a9fe3-Abstract-Conference.html}
}

@article{daniel2024ddlp,
  author = {Daniel, Tal and Tamar, Aviv},
  title = {{DDLP}: Unsupervised Object-centric Video Prediction with Deep Dynamic Latent Particles},
  journal = {Transactions on Machine Learning Research},
  year = {2024},
  url = {https://openreview.net/forum?id=Wqn8zirthg}
}

@inproceedings{lin2020gswm,
  author = {Lin, Zhixuan and Wu, Yi-Fu and Peri, Skand and Fu, Bofeng and Jiang, Jindong and Ahn, Sungjin},
  title = {Improving Generative Imagination in Object-Centric World Models},
  booktitle = {Proceedings of the 37th International Conference on Machine Learning},
  series = {Proceedings of Machine Learning Research},
  volume = {119},
  pages = {6140--6149},
  year = {2020},
  url = {https://proceedings.mlr.press/v119/lin20f.html}
}

@inproceedings{song2024ock,
  author = {Song, Yeon-Ji and Kim, Jaein and Choi, Suhyung and Kim, Jin-Hwa and Zhang, Byoung-Tak},
  title = {{OCK}: Unsupervised Dynamic Video Prediction with Object-Centric Kinematics},
  booktitle = {Proceedings of the IEEE/CVF International Conference on Computer Vision (ICCV)},
  year = {2025},
  pages = {11359--11368},
  doi = {10.1109/ICCV51701.2025.01057},
  url = {https://openaccess.thecvf.com/content/ICCV2025/html/Song_OCK_Unsupervised_Dynamic_Video_Prediction_with_Object-Centric_Kinematics_ICCV_2025_paper.html}
}

@article{invariant2026,
  author = {Bao, Richard},
  title = {Correcting a learned physical invariant improves world-model rollouts},
  journal = {arXiv preprint arXiv:2608.23526},
  year = {2026},
  doi = {10.48550/arXiv.2608.23526},
  url = {https://arxiv.org/abs/2608.23526}
}

@article{fbfm2026,
  author = {Li, Peize and Zhang, Ruimeng and Zhang, Ru and Huang, Cong and Chen, Kai and Zhang, Shanghang},
  title = {{FBFM}: A Training-Free Asynchronous Feedback Mechanism for Flow-Matching in World-Action Models Execution},
  journal = {arXiv preprint arXiv:2607.29235},
  year = {2026},
  doi = {10.48550/arXiv.2607.29235},
  url = {https://arxiv.org/abs/2607.29235}
}

@inproceedings{wu2024freeinit,
  author = {Wu, Tianxing and Si, Chenyang and Jiang, Yuming and Huang, Ziqi and Liu, Ziwei},
  title = {{FreeInit}: Bridging Initialization Gap in Video Diffusion Models},
  booktitle = {Computer Vision -- ECCV 2024},
  year = {2024},
  series = {Lecture Notes in Computer Science},
  volume = {15061},
  pages = {378--394},
  doi = {10.1007/978-3-031-72646-0_22},
  url = {https://link.springer.com/chapter/10.1007/978-3-031-72646-0_22}
}

@inproceedings{xue2025phyt2v,
  author = {Xue, Qiyao and Yin, Xiangyu and Yang, Boyuan and Gao, Wei},
  title = {{PhyT2V}: {LLM}-Guided Iterative Self-Refinement for Physics-Grounded Text-to-Video Generation},
  booktitle = {Proceedings of the IEEE/CVF Conference on Computer Vision and Pattern Recognition (CVPR)},
  year = {2025},
  pages = {18826--18836},
  url = {https://openaccess.thecvf.com/content/CVPR2025/html/Xue_PhyT2V_LLM-Guided_Iterative_Self-Refinement_for_Physics-Grounded_Text-to-Video_Generation_CVPR_2025_paper.html}
}

@inproceedings{memobench,
  title = {{MemoBench}: Benchmarking World Modeling in Dynamically Changing Environments},
  author = {Chen, Haoyu and Zhou, Kaichen and Hua, Hang and Zhang, Kaile and Qian, Jingwen and Ma, Wufei and Chen, Haonan and Liu, Chunjiang and Zhao, Yizhou and Wang, Xiaoyuan and Li, Weiyue and Yuille, Alan and Liang, Paul Pu and Du, Yilun},
  booktitle = {Computer Vision -- ECCV 2026},
  year = {2026},
  series = {Lecture Notes in Computer Science},
  volume = {17067},
  pages = {658--676},
  publisher = {Springer},
  doi = {10.1007/978-3-032-37174-4_38},
  url = {https://link.springer.com/chapter/10.1007/978-3-032-37174-4_38}
}
}

\clearpage
\setcounter{page}{1}
\maketitlesupplementary
\raggedbottom
\suppressfloats[t]
\appendix
\makeatletter
\setlength{\@dblfptop}{0pt}
\setlength{\@dblfpsep}{10pt}
\setlength{\@fptop}{0pt}
\setlength{\@fpsep}{10pt}
\makeatother
\renewcommand{\topfraction}{0.95}
\renewcommand{\dbltopfraction}{0.95}
\renewcommand{\textfraction}{0.05}
\renewcommand{\floatpagefraction}{0.85}
\renewcommand{\dblfloatpagefraction}{0.85}
\setcounter{topnumber}{3}
\setcounter{dbltopnumber}{3}
\setcounter{totalnumber}{5}
\setlength{\textfloatsep}{10pt plus 2pt minus 2pt}
\setlength{\dbltextfloatsep}{10pt plus 2pt minus 2pt}
\setlength{\floatsep}{8pt plus 2pt minus 2pt}
\setlength{\dblfloatsep}{10pt plus 2pt minus 2pt}
\setlength{\intextsep}{8pt plus 2pt minus 2pt}
\captionsetup{skip=4pt}
\section{Benchmark Construction Details}
\label{sec:supp-construction}

\subsection{Predictive Video Pair Construction Details}
\label{sec:supp-predictive-pairs}
We render predictive video pairs in Blender using the Cycles renderer (64 samples, denoising enabled) at \(128\times128\) resolution, with 48 frames per video. Each scene contains 1--5 task objects, with optional occluders or supports, against a matte gray ground plane and backdrop. Scenes are illuminated by an area light (750 W, size 3.0) and viewed through a stationary orthographic camera (56° X-axis rotation, orthographic scale 3.65). Camera and light positions vary slightly across scenes but remain identical within each pair. The scenes use 24 object variants.

\begin{figure}[t]
    \centering
    \includegraphics[width=0.8\columnwidth]{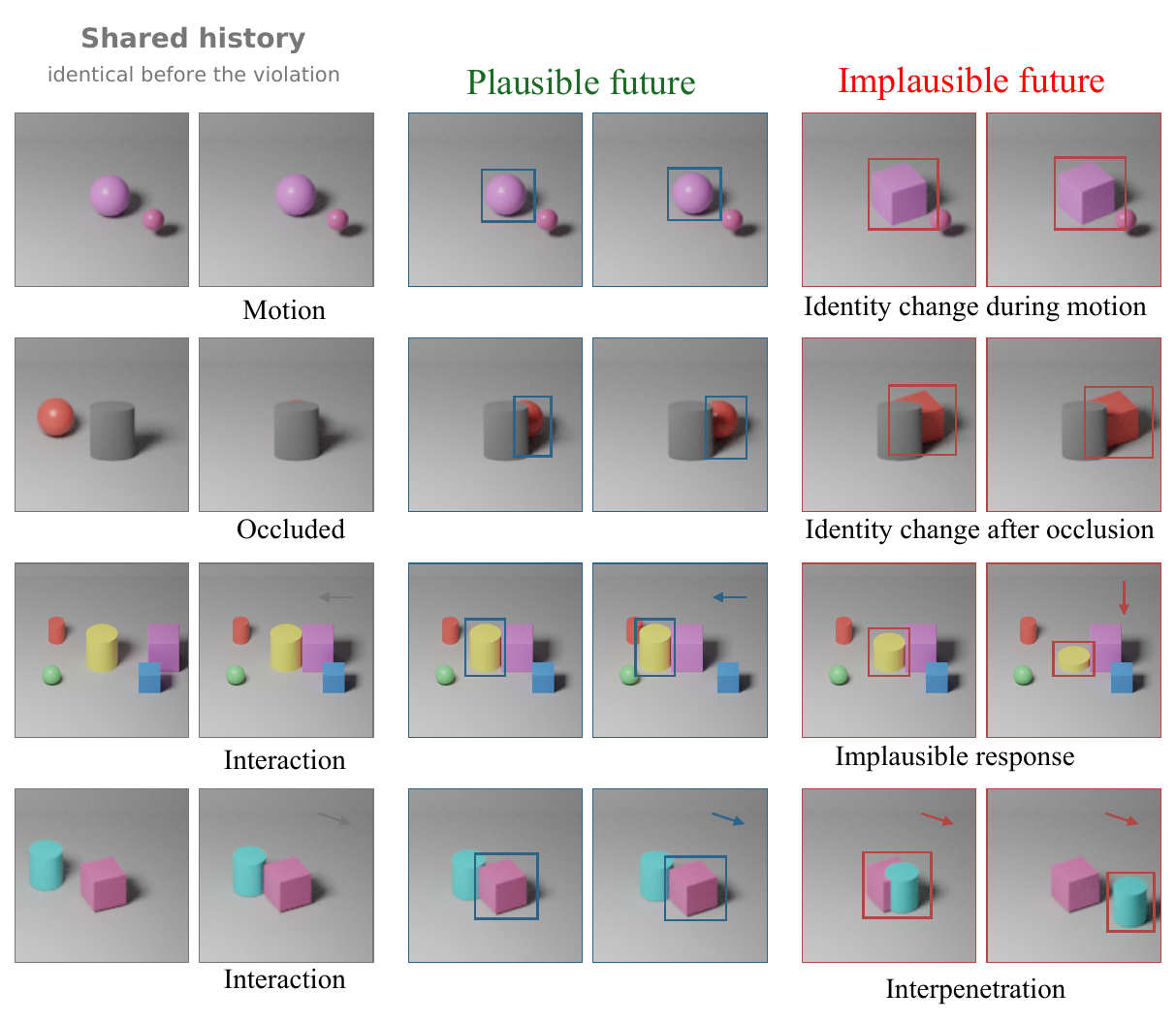}
    \caption{Examples of physical violations.}
    \label{fig:benchmark_scenes}
\end{figure}

In each implausible video, the target object's state is modified from the annotated violation onset onward. Tab.~\ref{tab:supp-violations} lists the violation types and how each is implemented, and Fig.~\ref{fig:benchmark_scenes} shows examples. The onset $t_n^v$ is the first frame at which the implausible video differs from its plausible counterpart. The rendering script automatically records this frame index when introducing the violation and stores it in the metadata of each video pair.

\begin{table*}[!tp]
\centering
\caption{Violation categories in the predictive benchmark.}
\label{tab:supp-violations}
\small
\renewcommand{\arraystretch}{1.15}
\begin{tabularx}{\textwidth}{@{}llXr@{}}
\toprule
\textbf{Criterion} & \textbf{Violation} & \textbf{Implementation} & \textbf{Pairs} \\
\midrule
SP & Disappearance
& Make the target disappear during motion.
& 100 \\
SP & Identity Change
& Change the target's color or shape.
& 100 \\
SP & Reappearance Error
& After occlusion, make the target reappear with a different shape, or fail to reappear.
& 100 \\
\midrule
IE & Motion Anomaly
& Make the object turn, rebound, or rise without a corresponding force.
& 100 \\
IE & Interpenetration
& Make the object pass through another solid object or sink into the ground.
& 100 \\
IE & Post-contact Error
& After impact, make the struck object remain still, move in the wrong direction, or respond with excessive motion.
& 100 \\
\midrule
\multicolumn{3}{r}{\textbf{Total}} & \textbf{600} \\
\bottomrule
\end{tabularx}
\end{table*}

\subsection{Generative Prompt Construction Details}
\label{sec:supp-generative-prompts}
SP prompts comprise 150 moving-occlusion and 150 static cover-and-reveal scenarios. Their schematic templates are ``[object] moves behind [occluder], becomes hidden, and reappears'' and ``[object] remains stationary while [cover] obscures it and is then removed,'' respectively. \textbf{IE prompts} comprise 300 interaction scenarios, with 50 prompts for each of the six material pairings formed from rigid, elastic, and soft objects. Their schematic template is ``[object A] interacts with [object B] in [scene].'' The prompts specify the target event but do not prescribe the object's state consistency or its physical response to the interaction. Tab.~\ref{tab:supp-prompt-examples} gives examples.

\begin{table}[!t]
  \centering
  \caption{Examples of generative prompts. Bold text highlights the target events.}
  \label{tab:supp-prompt-examples}
  \footnotesize
  \setlength{\tabcolsep}{2pt}
  \renewcommand{\arraystretch}{1.1}
  \begin{tabular}{@{}p{0.22\columnwidth}p{0.08\columnwidth}p{0.62\columnwidth}@{}}
    \toprule
    \textbf{Scenario} & \textbf{ID} & \textbf{Prompt} \\
    \midrule
    \textbf{SP}: moving occlusion & 015 &
    A yellow golf ball bounces down a grassy slope,
    \textbf{passes behind} a sandbag and
    \textbf{is hidden from view}, then \textbf{emerges}
    from the other side of the sandbag. \\
    \addlinespace[3pt]
    \textbf{SP}: static cover-and-reveal & 007 &
    A black clip sits on a table.
    A handkerchief \textbf{is placed over it},
    then \textbf{taken off}. \\
    \addlinespace[3pt]
    \textbf{IE}: interaction & 101 &
    A tennis ball and a basketball
    \textbf{roll toward each other} on a gym floor
    and directly \textbf{collide}. \\
    \bottomrule
  \end{tabular}
\end{table}

\subsection{Generative Prompt Review Details}
\label{sec:supp-quality-control}

\noindent For generative prompts, two reviewers independently check each prompt for scene plausibility and for hints about the outcome. GPT-5.4 and DeepSeek-V4 additionally flag semantic conflicts using the following instruction template.

\begin{quote}\small
Audit each text-to-video prompt independently. Check whether (1) the scene and target event are physically plausible, (2) the wording contains a semantic contradiction, and (3) the prompt specifies a physical outcome that should remain open.

For SP moving-occlusion prompts, hiding and reappearance are required events, not outcome leakage. For SP static-reveal prompts, covering and uncovering are required events. Flag only additional requirements that predetermine the object's post-event identity, appearance, position, or trajectory. For IE prompts, the intended interaction is a required event, material properties, initial motion, and the actions leading to the interaction may be specified, but the resulting changes in the objects' motion, shape, or appearance must remain unspecified.

Do not polish, expand, or shorten a valid prompt. For each prompt, return its ID, a verdict (pass, flag, or uncertain), the exact problematic phrase, a brief reason, and the smallest edit needed. Use null for the phrase and edit when the verdict is pass. Return JSON only.
\end{quote}

\section{Evaluation Details}
\label{sec:supp-evaluation}

\subsection{Computation of AUC and Localization MAE}
\label{sec:auxiliary-metrics}

We compute AUC and Localization MAE separately for SP and IE, with $N=300$ pairs per criterion. Each pair provides eight consecutive shared historical frames, and predictions are evaluated over the following six frames, using zero-based indexing. This common protocol fixes the available observation window and prediction horizon across models. Predictors requiring shorter contexts use the latest historical states within this window.
\paragraph{AUC.}
For each model $m$, we use the mean prediction errors to assign a score to each plausible and implausible future. To reduce the effect of differences in overall error magnitude across video pairs, we divide each error by the sum of the two errors within the same pair:
\begin{equation}
s^{q}_{n,m}
=
\frac{\overline{E}^{q}_{n,m}}
{\overline{E}^{P}_{n,m}+\overline{E}^{I}_{n,m}+\epsilon},
\qquad q\in\{P,I\},
\end{equation}
where $n$ indexes video pairs, $P$ and $I$ denote plausible and implausible futures, respectively, and $\epsilon=10^{-12}$ prevents division by zero. 
For each model, the $N$ pairs provide $2N$ scores: $N$ for plausible futures and $N$ for implausible futures. We compute AUC from these scores. Equivalently, we compare each implausible future's score with every plausible future's score. Each comparison contributes 1 if the implausible future has the higher score, 0.5 if the scores are equal, and 0 otherwise. AUC is the average over these $N^2$ comparisons, reported as a percentage.

\paragraph{Localization MAE.}
We detect the onset as the first of two consecutive evaluated future frames where the prediction is closer to the plausible future. For pairs with $\mathrm{PairAcc}=1$ and a detected onset, we report the mean absolute difference between the detected and annotated onset frames. The error is measured in original video frames (lower is better) and is undefined if no pair qualifies.

\subsection{Annotation Procedure and Agreement}
\label{sec:supp-annotation}

\begin{figure}[!htbp]
  \centering
  \includegraphics[width=\columnwidth]{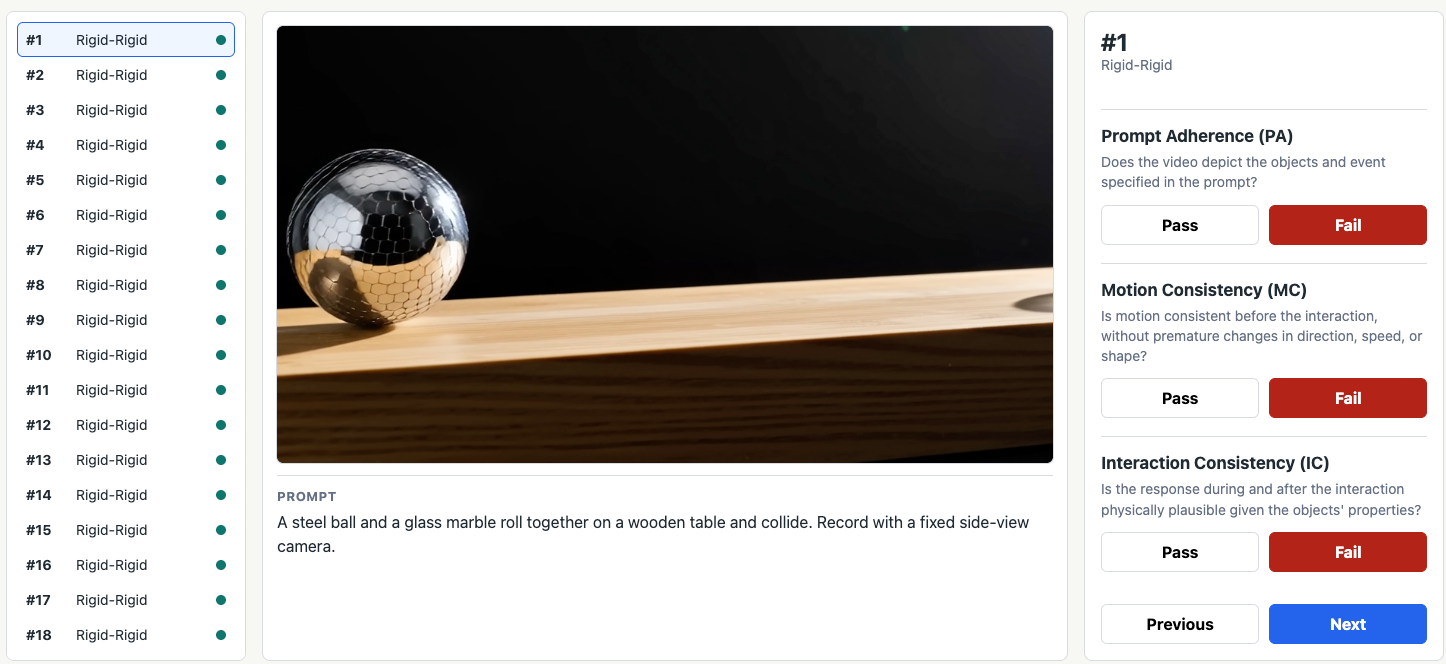}
  \caption{Annotation interface.}
  \label{fig:supp-annotation-ui}
\end{figure}

\noindent\textbf{Annotation interface.} Fig.~\ref{fig:supp-annotation-ui} shows the interface used for human annotation. For each generated video, annotators see the prompt and the video, and give a pass/fail judgment on each metric of the corresponding criterion: PA, AC, and TC for SP, and PA, MC, and IC for IE.

\noindent\textbf{Inter-annotator agreement.} We compute Fleiss' $\kappa$ from three annotators' original judgments on 5,400 videos, 2,700 each for SP and IE. The scores are 0.743 (PA), 0.717 (AC), and 0.703 (TC) for SP, and 0.738 (PA), 0.684 (MC), and 0.658 (IC) for IE. Overall, these scores indicate relatively high agreement on binary judgments. PA shows the highest agreement in both dimensions, likely because annotators can directly verify the objects and events specified in the prompt. IC requires assessing whether responses are physically plausible given prior motion and material properties. This additional physical reasoning may explain its lower agreement.

\section{HSR Implementation Details}
\label{sec:supp-hsr}

\subsection{Rectifying Predicted States}
\label{sec:hsr-predictive-supp}

\noindent\textbf{Closest point for the basic projection.}
Let $c$ be the historical mean, $R$ the largest historical deviation, and $d=\|y-c\|_2$. When $y$ is outside the ball ($d>R$), any point $z$ inside it satisfies
\begin{equation}
\|y-z\|_2
\geq \|y-c\|_2-\|z-c\|_2
\geq d-R.
\end{equation}
Thus, bringing $y$ into the ball requires moving it by at least $d-R$. The unit direction from $y$ toward $c$ is $(c-y)/d$. Moving by $d-R$ in this direction gives
\begin{equation}
\begin{aligned}
a
&=y+(d-R)\frac{c-y}{d}\\
&=c+\frac{R}{d}(y-c)\\
&=\frac{R}{d}y+\left(1-\frac{R}{d}\right)c.
\end{aligned}
\end{equation}
The constructed point satisfies $\|a-c\|_2=R$ and $\|y-a\|_2=d-R$. It therefore lies on the boundary and attains the lower bound: no point in the ball can be reached with a smaller change to $y$. Equality requires $z$ to lie on the segment from $c$ to $y$ at distance $R$ from $c$, so $a$ is the unique closest point.

Comparing the expanded solution with $a=(1-\beta)y+\beta c$ gives $\beta=1-R/d$. When $d\leq R$, the prediction is already inside the ball and $\beta=0$. Combining these cases recovers the basic projection weight $\beta=\max(0,1-R/d)$, with $\beta=0$ when $d=0$. This establishes that the basic correction in the main text makes the smallest change needed to place the prediction inside the historical ball.

\noindent\textbf{Implementation.}
Historical observations may cover only a short initial segment of an object's evolution, so later valid states may exceed the observed range. We therefore allow a wider radius $\alpha R$, with $\alpha\geq1$, and use $\eta\in[0,1]$ to control the correction strength:
\begin{equation}
a=(1-\beta)y+\beta c,\qquad
\beta=\eta\max\!\left(0,1-\frac{\alpha R}{d}\right),
\end{equation}
with $\beta=0$ when $d=0$. Predictions within radius $\alpha R$ remain unchanged. For predictions outside it, $\eta=1$ moves them to the boundary, while smaller $\eta$ applies only a fraction of that movement and leaves them outside the ball. Setting $\alpha=\eta=1$ recovers the basic projection.

DDLP and G-SWM correct appearance vectors using histories filtered by presence and visibility. OCVP-Seq, SAVi, and SlotFormer correct complete slots using eight historical states. V-JEPA 2 and VideoMAE-V2 use spatially averaged features from four two-frame history blocks, while DINO-Foresight uses its last five encoded historical frames. For these feature models, the change in the mean is added to every spatial token at the corresponding time step. DDLP and G-SWM apply correction within the prediction loop. OCVP-Seq and SAVi correct outputs for SP, for IE, they correct only the next-step input while retaining the current output. SlotFormer, V-JEPA 2 (ViT-G), and DINO-Foresight correct prediction outputs. V-JEPA 2 (ViT-L) and VideoMAE-V2 correct future features at selected intermediate layers.

Weights and forward-pass counts remain unchanged. During inference, correction uses only historical observations and the model's own predictions. At the first step of the DINO-Foresight evaluation, the last observed frame's features are masked and reconstructed, but the reconstruction is scored against the next frame's features. The baseline and HSR results for DINO-Foresight are therefore diagnostic only and should not be used for formal comparisons or as evidence of HSR effectiveness. For each model and criterion, we selected one configuration on the same pairs used for evaluation and report all metrics under that configuration.

\subsection{Rectifying Generated States}
\label{sec:supp-hsr-generative}

We apply HSR only to open-source models, since rectification requires access to the latents at each denoising step, which closed-source models do not expose.

\noindent\textbf{Segmentation and trajectory prediction.} We use SAM3 to segment the target, the occluder, and the interacting object in the initial video. For SP, MYRIAD predicts the target's motion during occlusion and after reappearance from the last frame before occlusion in which the target is fully visible. For IE, MYRIAD predicts the target's motion up to contact from the first frame in which the target is fully visible and not yet in contact.

\noindent\textbf{Rectified denoising steps.} We rectify only the early denoising steps and leave the last steps unchanged, so that the rectified region blends naturally with its surroundings. The number of rectified steps is set separately for each model. At each rectified step, SAM3 locates the target in the current prediction.

\noindent\textbf{In-region and out-of-region handling.} Inside the region predicted by MYRIAD, the current latent is blended with the reference latent as in Eq.~\ref{eq:hsr-blend}. Outside this region, latents occupied by a wrongly placed target or its residual traces are replaced with the latents of the same positions when the target does not occupy them. The rectified latents are then fed back to the frozen model to continue sampling.

\noindent\textbf{Covariance estimation.} At each denoising step, we estimate a shared channel covariance from latent changes at aligned target locations across reliable early frames. Limited historical observations can make this estimate unstable or singular. We therefore apply oracle approximating shrinkage (OAS), which blends the sample covariance with a scaled identity matrix using a weight estimated from the samples. A small positive diagonal term ensures that the resulting covariance $C$ is invertible for computing the Mahalanobis distance.

\newsavebox{\hsrbox}
\sbox{\hsrbox}{\includegraphics{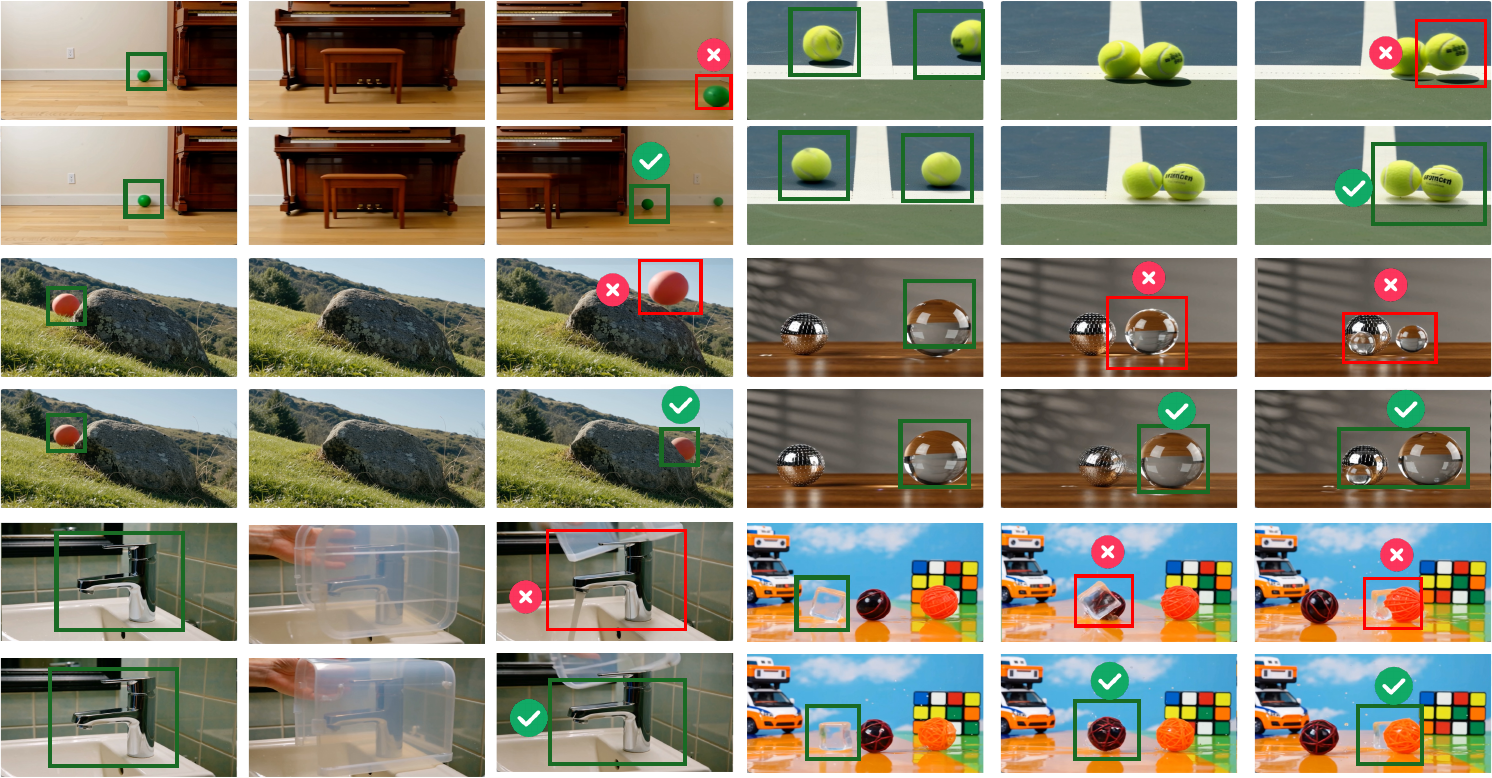}}

\begin{figure*}[!tp]
  \centering
  \captionsetup[subfigure]{hypcap=true,justification=centering}
  \begin{subfigure}[t]{0.45\textwidth}
    \centering
    \includegraphics[trim=0 0 {0.5\wd\hsrbox} 0,clip,width=\linewidth]{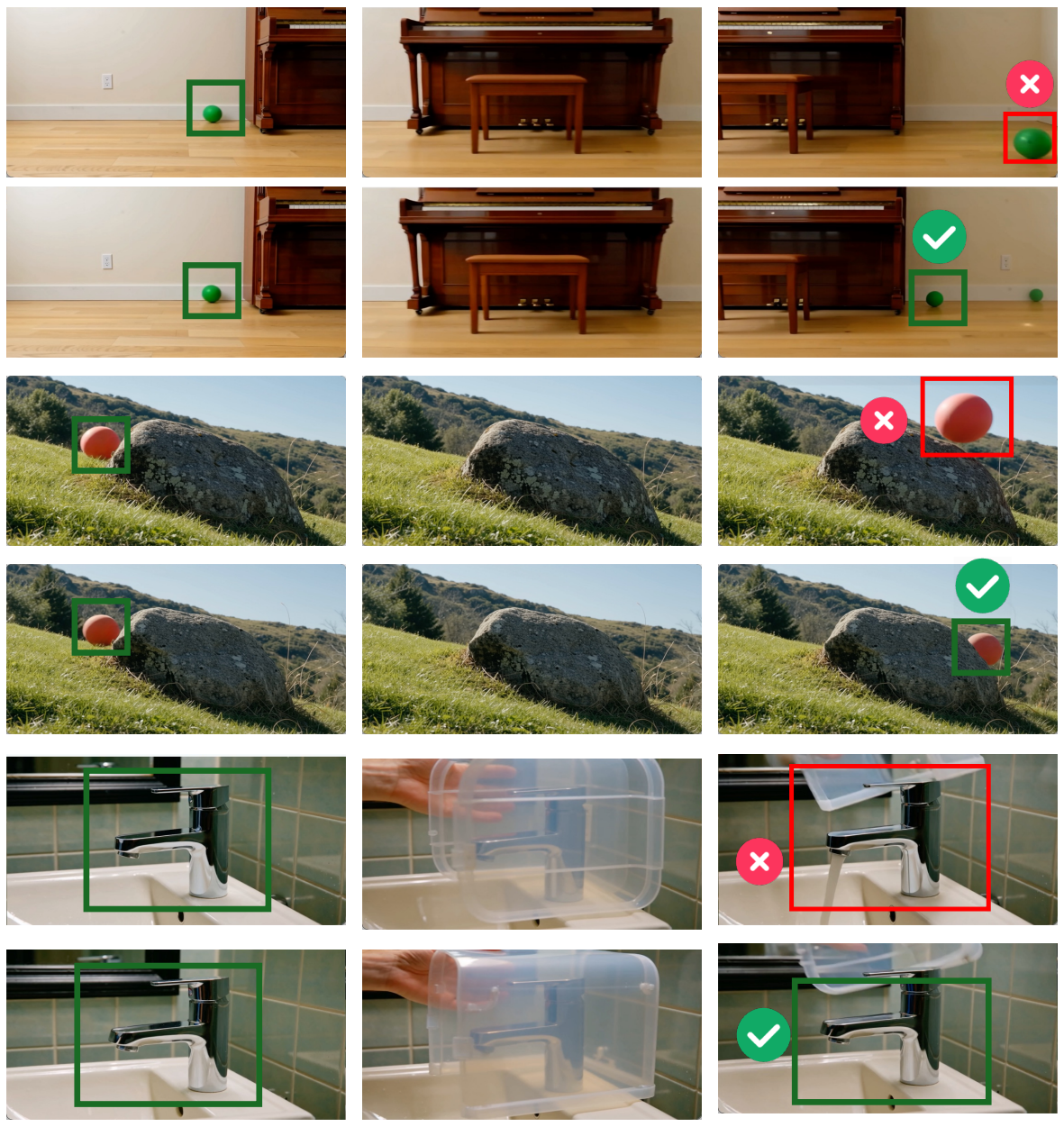}
    \caption{Rectifying states after occlusion}
    \label{fig:supp-hsr-sp}
  \end{subfigure}\hfill
  \begin{subfigure}[t]{0.45\textwidth}
    \centering
    \includegraphics[trim={0.5\wd\hsrbox} 0 0 0,clip,width=\linewidth]{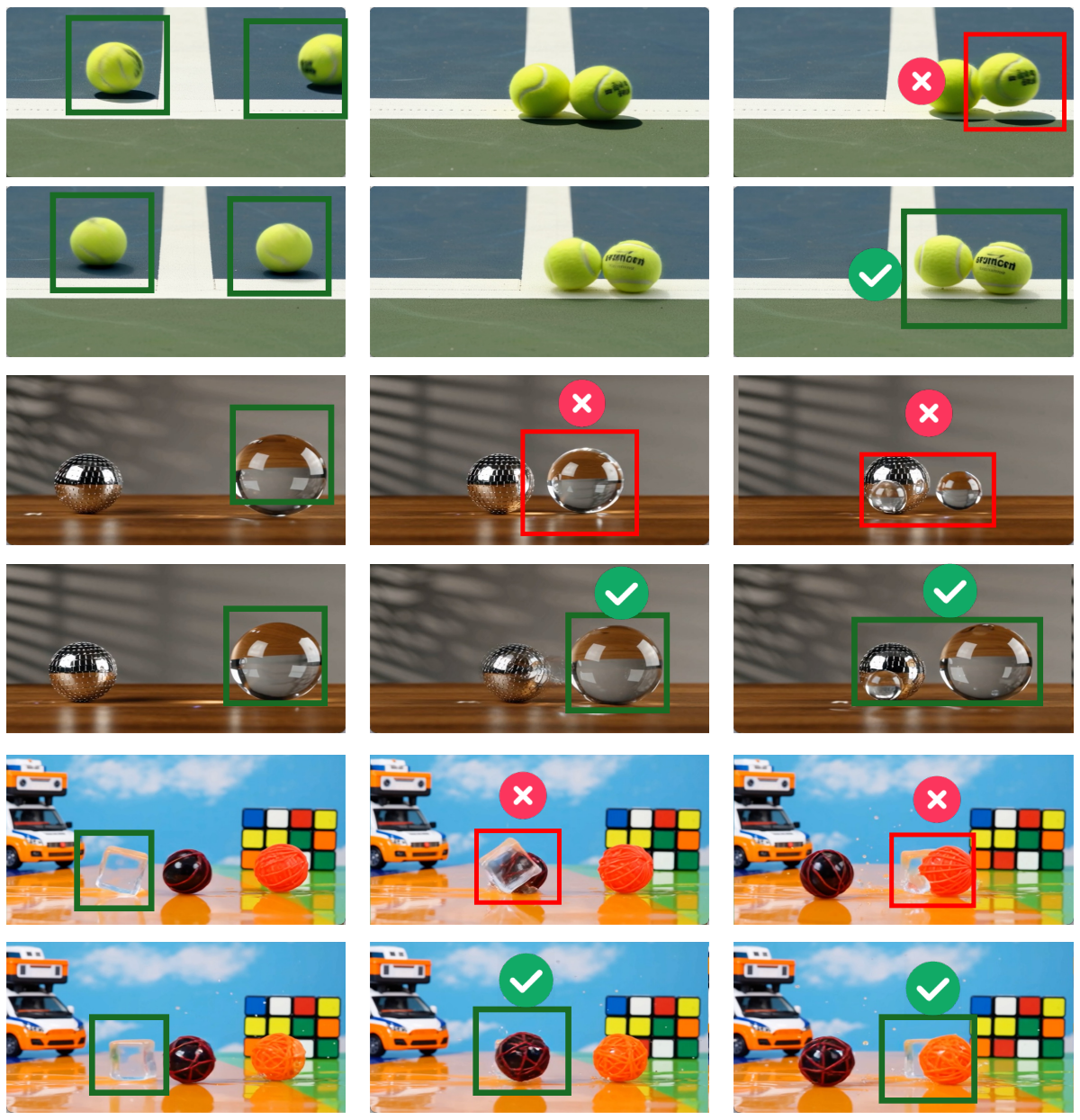}
    \caption{Rectifying states before and at contact}
    \label{fig:supp-hsr-ie}
  \end{subfigure}

  \caption{\textbf{Additional examples of rectifying generated videos with HSR.} Each example compares the original video (top) with HSR (bottom). (a) SP with moving occlusion and static cover-and-reveal: HSR restores the trajectory or state after reappearance. (b) IE: HSR keeps object states correct before and at contact, so the interactions remain plausible.}
  \label{fig:supp-hsr-examples}
\end{figure*}

\subsection{Additional HSR Examples}
\label{sec:supp-hsr-examples}
Figure.~\ref{fig:supp-hsr-examples} shows six additional examples of HSR on generated videos. Each example occupies two rows: the original video (top) and the video after HSR (bottom). Green boxes mark correct object states, and red boxes mark erroneous states.
Fig.~\ref{fig:supp-hsr-examples}a shows SP examples. A green ball moving behind a piano reappears at an abnormal position, after HSR, it reappears where its earlier motion predicts. A red ball passing behind a rock is rectified in the same way. A faucet starts running water after being covered and revealed, although nothing turns it on, HSR restores its pre-cover state.
Fig.~\ref{fig:supp-hsr-examples}b shows IE examples in which errors arise at or before contact. When the two balls collide, the ball on the right responds abnormally. After HSR, the two balls interact normally. A glass ball gradually shrinks as it moves, resulting in an incorrect response when it interacts with the metal ball. After HSR, it retains its size and interacts normally with the metal ball. An ice cube deviates from its original trajectory and passes through the black ball. This leads to an abnormal collision with the orange ball, during which the cube breaks apart unnaturally. After HSR, the cube retains its shape and both interactions appear physically plausible.

\section{Experimental Setup Details}
\label{sec:supp-setup}

\subsection{Evaluated Models}
\label{sec:supp-models}
Table~\ref{tab:supp-models} lists the evaluated variant of each model. LTX-Video recommends detailed, temporally ordered prompts, and its released configuration enhances prompts shorter than 120 words. We disabled enhancement to preserve the original, outcome-neutral prompts. This difference from the default workflow may contribute to the static outputs observed. Its results therefore characterize performance under our controlled prompting protocol and should not be attributed solely to deficiencies in physical modeling.

\begin{table*}[!tp]
  \centering
  \caption{Models evaluated in the predictive and generative tracks.}
  \label{tab:supp-models}
  \footnotesize
  \renewcommand{\arraystretch}{0.93}
  \begin{tabular}{@{}p{0.27\textwidth}p{0.66\textwidth}@{}}
    \toprule
    Model & Evaluated variant or local identifier \\
    \midrule
    \multicolumn{2}{@{}l}{\textit{Predictive models}} \\
    VideoMAE-V2 & ViT-g/14 hybrid, \texttt{vit\_g\_hybrid\_pt\_1200e.pth} \\
    V-JEPA 2 (ViT-G) & ViT-g/16, FPC64, 256px \\
    V-JEPA 2 (ViT-L) & ViT-L/16, FPC64, 256px \\
    DINO-Foresight & DINOv2 ViT-B/14-reg, \texttt{dinof\_highres.ckpt} \\
    DDLP & ObjectDynamicsDLP, OBJ3D-128 checkpoint \\
    G-SWM & OBJ3D checkpoint \\
    OCVP-Seq & OBJ3D SAVi encoder and OCVP-Seq predictor \\
    SAVi + Transformer & OBJ3D SAVi encoder and Transformer predictor \\
    SlotFormer & OBJ3D SAVi encoder and SlotFormer dynamics model \\
    \midrule
    \multicolumn{2}{@{}l}{\textit{Open-source generative models}} \\
    Wan2.2 & \texttt{Wan-AI/Wan2.2-T2V-A14B} \\
    HunyuanVideo & \texttt{hunyuan-video-t2v-720p} checkpoint; LLaVA-Llama-3-8B and CLIP text encoders \\
    CogVideoX1.5-5B & \texttt{CogVideoX1.5-5B} \\
    SkyReels-V2 & \texttt{SkyReels-V2-T2V-14B} \\
    LTX-Video & \texttt{ltxv-13b-0.9.8-dev} \\
    Alice & \texttt{Alice-T2V-14B-MoE} \\
    \midrule
    \multicolumn{2}{@{}l}{\textit{Closed-source generative models}} \\
    Jimeng 3.0 & API model \texttt{jimeng\_t2v\_v30} \\
    Kling 3.0 & API model \texttt{kling-v3} \\
    Hailuo 2.3 & API model \texttt{MiniMax-Hailuo-2.3} \\
    \bottomrule
  \end{tabular}
\end{table*}

\subsection{Additional Generated Examples}
\label{sec:supp-gen-examples}
\begin{figure*}[!tp]
  \centering
  \includegraphics[width=0.75\textwidth]{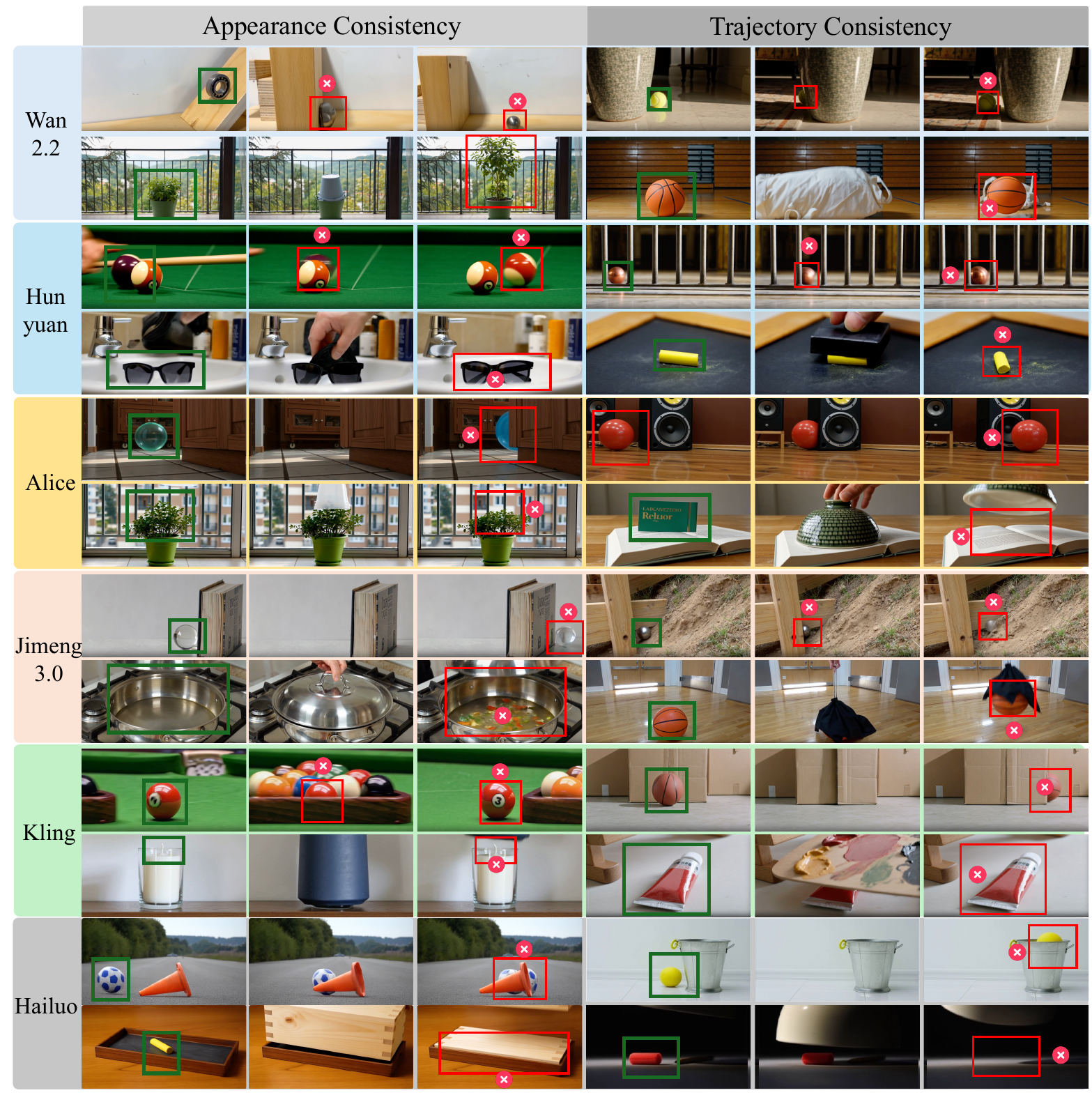}
  \caption{Representative SP failure cases on appearance consistency (AC) and trajectory consistency (TC).}
  \label{fig:supp-gen-sp}
\end{figure*}

\begin{figure*}[!tp]
  \centering
  \includegraphics[width=\textwidth]{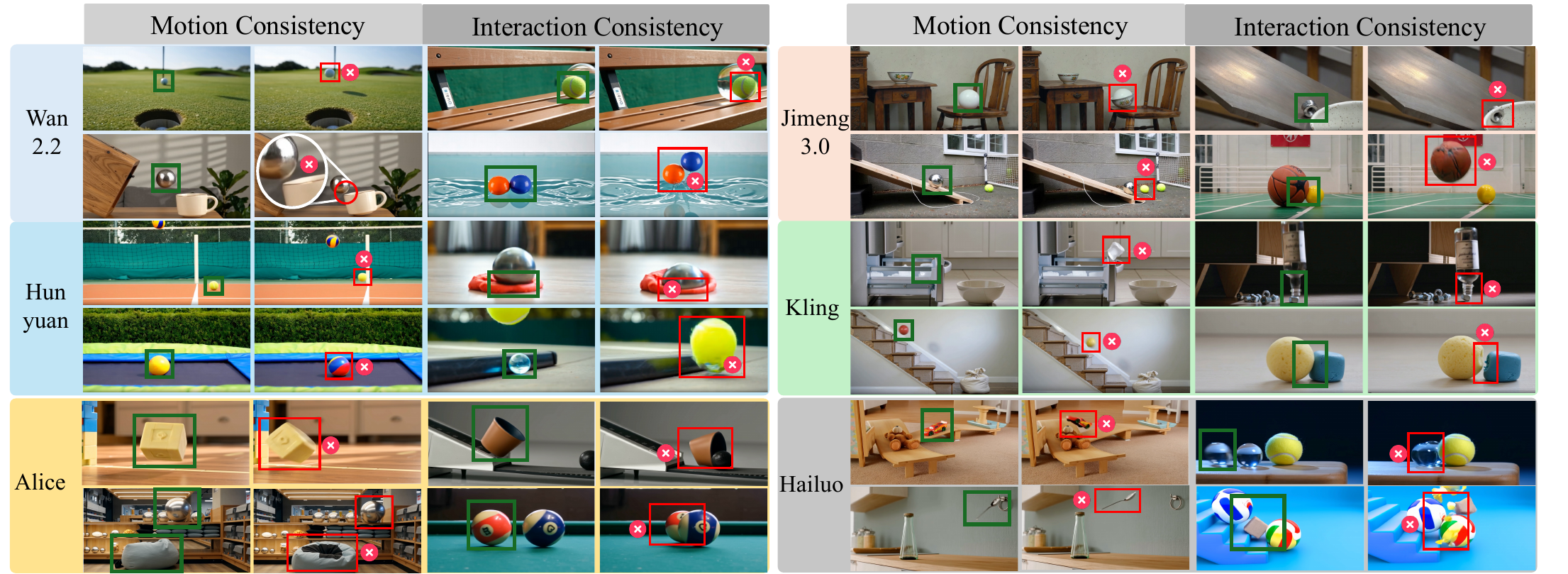}
  \caption{Representative IE failure cases on motion consistency (MC) and interaction consistency (IC).}
  \label{fig:supp-gen-ie}
\end{figure*}

Figs.~\ref{fig:supp-gen-sp} and~\ref{fig:supp-gen-ie} show representative failure cases across generative models. For each model, we show two examples under each metric, with red boxes highlighting erroneous object states. In SP, objects may change appearance after occlusion or reappear at positions inconsistent with their previous motion. In IE, failures include abnormal motion before interaction and implausible responses during interaction, such as penetration or incorrect deformation. These errors involve different object properties and occur at different stages of an event. Preserving appearance does not ensure a correct trajectory, and maintaining motion before interaction does not ensure a plausible response during interaction. These examples illustrate why we evaluate these properties and stages separately.

\subsection{Visual Realism before and after Occlusion and Motion}
\label{sec:supp-realism}
\begin{figure*}[!tp]
  \centering
  \includegraphics[width=0.85\textwidth]{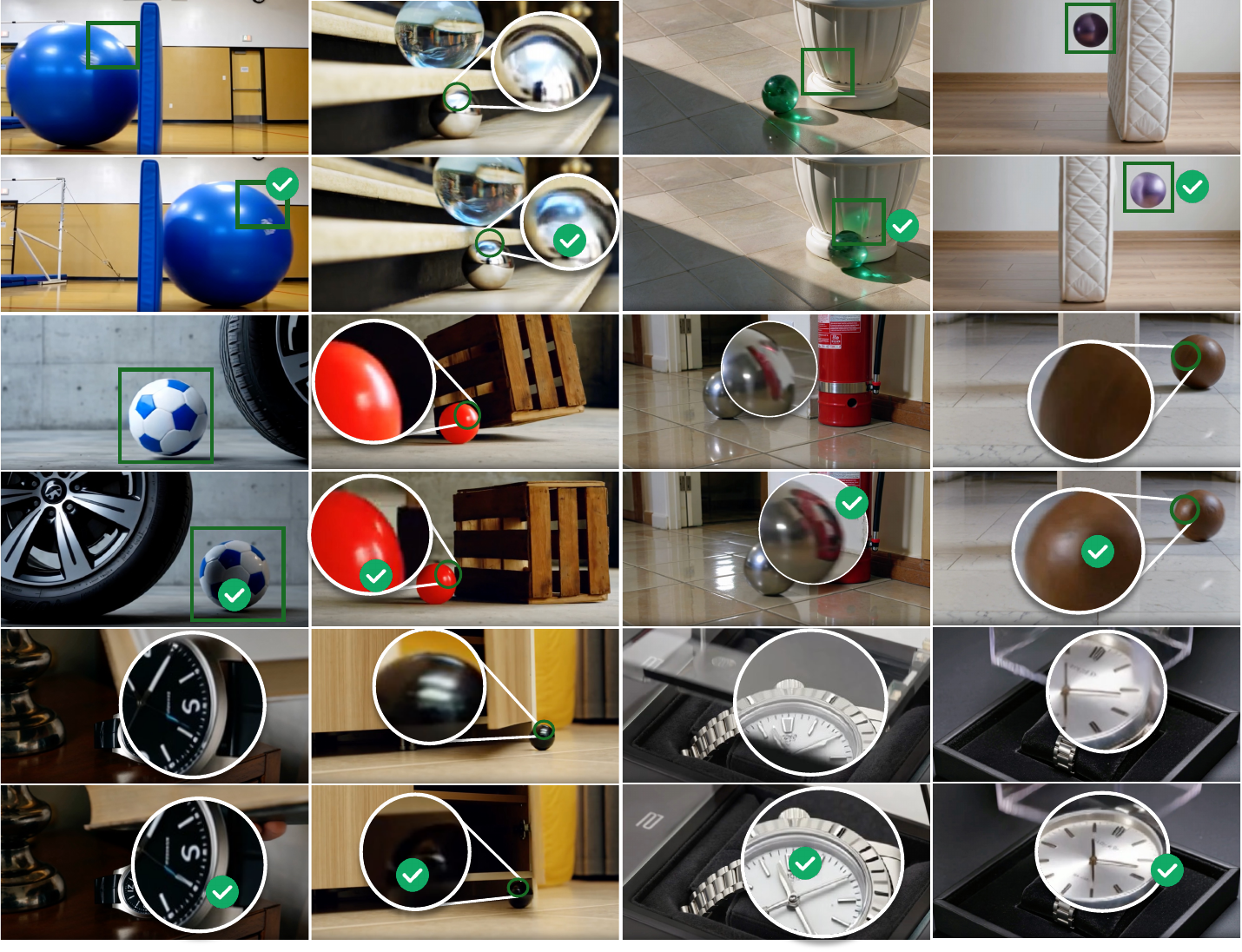}
  \caption{Lighting, shadows, and time before and after occlusion and motion in generated videos.}
  \label{fig:supp-realism}
\end{figure*}

Fig.~\ref{fig:supp-realism} illustrates visual realism in generated videos before and after occlusion and motion. The lighting and shadows remain coherent with the scene as objects move or become occluded and reappear. In the watch example, the displayed time advances as the event unfolds, reflecting the passage of time within the scene. These examples illustrate the visual realism already achieved by current models, echoing our discussion in Sec.~\ref{sec:main-results} that further progress should focus on modeling physically plausible object-state evolution.

\clearpage

\end{document}